\documentclass[a4paper,10pt]{article}

\usepackage[top=20mm, bottom=25mm, left=25mm, right=25mm]{geometry}

\usepackage{fontspec}

\usepackage{amsmath,amssymb,amsthm,mathtools}
\usepackage{bm}
\usepackage{colortbl}
\newcommand{\revision}[1]{#1}

\newcommand{\cnote}[1]{\textcolor{red}{\footnotesize\,[\textit{Check:} #1]}}
\usepackage{subcaption}
\usepackage{booktabs}
\usepackage{array}
\usepackage{threeparttable}
\usepackage{multirow}
\usepackage{float}
\usepackage{needspace}

\usepackage{algorithm}
\usepackage{algpseudocode}

\usepackage{siunitx}
\usepackage{enumitem}
\setlist[itemize]{noitemsep, topsep=2pt}
\setlist[enumerate]{noitemsep, topsep=2pt}

\usepackage[colorlinks=true, allcolors=blue]{hyperref}
\usepackage[nameinlink,noabbrev]{cleveref}

\usepackage{csquotes}

\usepackage[
  backend=biber,
  style=apa,
  natbib=true,
  maxcitenames=1,
  giveninits=true,
  uniquename=init,
  dashed=false
]{biblatex}

\title{\textbf{Privacy-Preserving Hierarchical Forecasting}}
\author{
  \small \textbf{Yingjie Zhao}$^{a,d,e}$, \textbf{Mahdi Abolghasemi}$^{a,d,e,*}$, \textbf{Sara Khalifa}$^{b,e}$, \textbf{Raja Jurdak}$^{c,e}$\\
  \small $^{a}$\textit{School of Mathematical Science, QUT, Brisbane, QLD 4000, Australia} \\ 
  \small $^{b}$\textit{School of Information Systems, QUT, Brisbane, QLD 4000, Australia} \\
   \small $^{c}$\textit{School of Computer Science, QUT, Brisbane, QLD 4000, Australia} \\
   \small $^{d}$\textit{Centre for Data Science, QUT, Brisbane, QLD 4000, Australia} \\
  \small $^{e}$\textit{Energy Transition Centre, QUT, Brisbane, QLD 4000, Australia} \\
  \small $^{*}$Corresponding author\\
  \texttt{\small \{y96.zhao, mahdi.abolghasemi, sara.khalifa, r.jurdak\}@qut.edu.au}
}
\date{} 

\usepackage{setspace}

\begin{document}
\begin{singlespace}
    \maketitle
\end{singlespace}

 \setstretch{1.5}

\begin{abstract}
Hierarchical Forecasting (HF) typically assumes that data from across the hierarchy are centrally available. In practice, these data may belong to different organisations and cannot always be shared because of privacy or commercial sensitivity. Nevertheless, forecasts must remain coherent across the hierarchy. To address this challenge, we propose Federated Hierarchical Forecasting (FHF), a two-stage framework combining federated learning with coordinator-assisted distributed forecast reconciliation. In FHF, forecast owners exchange locally computed contributions to obtain coherent forecasts, with results algebraically equivalent to centralised linear reconciliation. We also examine hierarchical topologies during federated aggregation, i.e. leaf-node (LN–FHF) and completely hierarchical (CH–FHF), which are more flexible and close to the real-world application. For providing formal privacy guarantee, we further extend FHF to Privacy-Preserving Hierarchical Forecasting (PPHF) by applying differential privacy (DP) mechanisms to releases during training and reconciliation. DP-FedAvg protects a client's training contribution in the released global models. Furthermore, two local DP mechanisms protect individual residuals and base forecasts used during computation of distributed reconciliation contributions. On empirical results of GEF2017 and AusGrid2013, FHF and PPHF eliminate incoherence, and PPHF further discuss the trade-off between privacy and forecasting accuracy.

\end{abstract}

\section{Introduction}

Hierarchical time series refer to related time series across multiple levels linked by cross-sectional or temporal aggregation constraints. For example, national energy demand is the sum of regional demands, each of which aggregates demand from local nodes. Similar aggregation structures are used in wind power forecasting \citep{p1_intro_energy2_ENGLISH2024101517}. Forecast reconciliation is widely used to ensure that forecasts are coherent across hierarchical levels, meaning that they satisfy the aggregation constraints. Such coherence is often required to support consistent decision-making across these levels. 

Most hierarchical forecasting methods assume common ownership or central access to observations and base forecasts, and usually adopt a two-stage forecasting framework, i.e., generating base forecasts for each series and then mapping the base forecasts to coherent forecasts. Centralised models can exploit recurring patterns across series but ordinarily require pooled observations \citep{p1_intro_localvsglobal_MONTEROMANSO20211632}, while reconciliation methods generally require all base forecasts at one location. This centralised assumption is restrictive when series are distributed and controlled by independent stakeholders. In electricity grids, for example, regulators, distribution system operators (DSOs), retailers, and households may own data at different levels or branches \citep{p1_intro_energy_MultiStakeholdersHierarchy_GUO2022105774}. Their observations may be regulated, and their forecasts may disclose expected demand, production, or inventory positions.

Federated learning (FL) addresses data centralisation during model training because clients can optimise a shared model while retaining their data locally \citep{p1_intro_FL_McMahan2016}. Each data (forecast) owner can then generate its base forecasts and in-sample residuals locally. However, FL does not ensure that independently generated forecasts satisfy the aggregation constraints. We therefore propose a coordinator to assist with a decentralised approach for computing existing reconciliations in a federated setting. The coordinator constructs a reconciliation matrix without pooling base forecasts. We combine federated training with proposed distributed reconciliation computations and propose a new framework called \emph{Federated Hierarchical Forecasting} (FHF). 

Data locality, however, is not a formal privacy guarantee. Model updates, residual information, and forecast-derived contributions are the three messages that may disclose sensitive information in FHF. Privacy-preserving approaches designed for hierarchical forecasting remain very limited. We apply separate differential privacy mechanisms to each message type. With a trusted aggregation server, DP-FedAvg protects one node-client's complete training contribution in the released global models. The residual and forecast mechanisms provide local privacy for individual residual or base forecast, conditional on fixed history bounds. The main contributions of this paper are:
\begin{itemize}
    \item We introduce distributed forecast reconciliation into federated learning and propose Federated Hierarchical Forecasting (FHF), which accommodates various forecasting models and reconciliation approaches. While maintaining accuracy and coherence, FHF can handle multi-level and even imbalanced HTS structures.

    \item We propose two hierarchical aggregation topologies inspired by HFL,i.e. Leaf-Node FHF (LN-FHF) and Complete-Hierarchy (CH-FHF), which support modified local aggregation in the upper-level aggregators. FHF and these variants eliminate coherence on the GEF2017 and AusGrid2013 datasets while possibly improving accuracy, compared with the conventional federated forecasting.
    
    \item We propose Privacy-Preserving Hierarchical Forecasting (PPHF) that combines FHF with DP-FedAvg and two other local DP mechanisms to provide privacy guarantees. PPHF also discuss trade-offs between privacy and accuracy across stages in FHF.
\end{itemize}

The remainder of the paper is organised as follows. Section~\ref{sec:literature-review} reviews learning paradigms and forecast reconciliation approaches. Section~\ref{sec:problem-formulation} presents preliminaries on hierarchical forecasting, federated learning, and differential privacy. Section~\ref{sec:proposed-framework} presents FHF and its hierarchical topology variants, states the system and threat model, and defines the differential privacy mechanisms. Section~\ref{sec:methodology} describes the datasets, forecasting model, experimental protocol, and evaluation measures. Section~\ref{sec:results} reports the empirical results, including the utility effects of the differential privacy mechanisms. Section~\ref{sec:conclusion} concludes and outlines future research.


\section{Literature Review}\label{sec:literature-review}

\subsection{Learning paradigms for forecasting}

\begin{figure}[H]
    \centering
    \includegraphics[width=\linewidth]{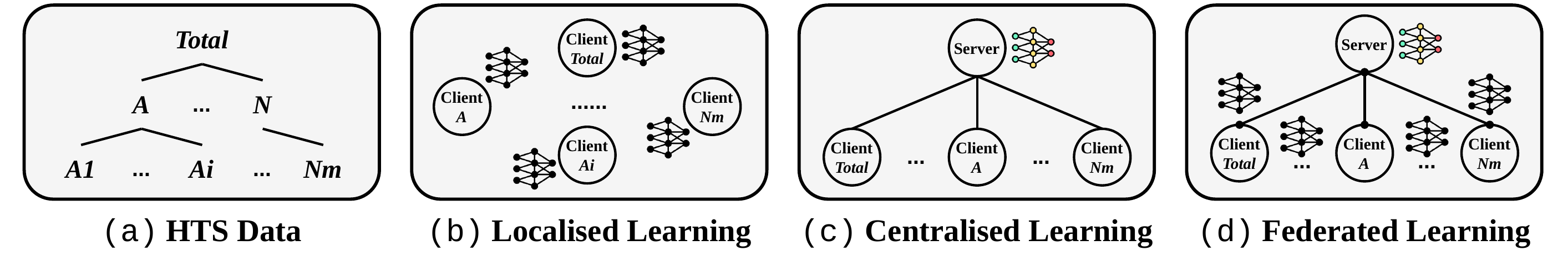}
    \caption{Learning paradigms for hierarchical time series forecasting. (b) Data and model for each client stored locally; (c) Each client uploads its data to a central server; (d) Each client uploads its model rather than its raw data, and the server aggregates the client updates into a global model.}
    \label{fig:learning-paradigms}
\end{figure}

Forecasting models can be classified into three types, namely local, global and collaborative forecasting models, by how information and parameters are shared across series. To avoid ambiguity, global forecasting \citep{p1_intro_localvsglobal_MONTEROMANSO20211632}, local forecasting, and collaborative forecasting \citep{p1_intro_localglobalcollaborative_Goncalves2021-gc} in the forecasting literature correspond to centralised learning, localised learning, and federated learning in the machine learning literature, respectively. We use the latter terminology. Figure~\ref{fig:learning-paradigms} summarises these learning paradigms for hierarchical time-series forecasting.

A \emph{localised} model fits a separate model to each series or stakeholder. Classical exponential-smoothing and ARIMA models are prominent examples \citep{p1_lr_fcstm_statsETS_ARIMA_JSSv027i03,p1_lr_fcstm_statsETS_HYNDMAN2002439}. Local modelling is simple, naturally retains observations at their source, and can represent unique dynamics. The limitations of localised learning become more pronounced as the hierarchy grows. The total number of fitted parameters increases with the number of series, short series provide limited estimation information, and a local model trained on one node does not learn recurring patterns observed elsewhere.

A \emph{centralised} model is trained jointly on a collection of series. Shared parameters allow the model to exploit recurring temporal patterns and can reduce the effective parameter count per series \citep{p1_intro_localvsglobal_MONTEROMANSO20211632}. Machine-learning models, including recurrent neural networks, decision trees, and gradient-boosting models, can use lagged observations, calendar variables, and exogenous covariates to learn nonlinear relationships \citep{p1_lr_fcstm_MLDL_masini2023mltsf}. In an HTS, a centralised model may exploit information across levels and branches \citep{p1_lr_recon_review_Athanasopoulos2024-dv}. The cost is that observations must normally be transferred to and stored by a central server for governance, security, and scalability matters.

\subsection{Federated Learning}

\emph{Federated learning} (FL) occupies an intermediate position, which enables multiple data owners to learn a shared model without transferring their raw observations to a centralised repository \citep{p1_lr_FL_survey_Kairouz2021}. FL begins with decentralised data, governed by different owners, across heterogeneous devices, and non-independently and identically distributed (non-IID). Consequently, FL is not only implementing training across distributed machines and datasets, but also data utility, statistical and deployment heterogeneities, asynchronous and partial participation, communication cost, and privacy exposure are defining directions for federated optimisation. The following paragraphs summarise these dimensions and their implications for multi-stakeholder hierarchical forecasting.

 FL is categorised into horizontal and vertical FLs. Horizontal FL enables clients jointly learning in similar feature spaces with different samples, whereas vertical FL allows clients holding different features for overlapping entities \citep{p1_lr_FL_taxonomy_Yang2019}. According to deployment scale, cross-device FL can involve a large, intermittently available population of resource-constrained devices, only a fraction of which participate in each communication round. Cross-silo FL typically involves a smaller and more stable set of organisations with greater computational capacity but stronger governance. Multi-stakeholder hierarchical forecasting, in which owners hold their own series under a similar or the same feature space, most can be naturally applied by horizontal cross-silo FL. Smart-meter applications may nevertheless have cross-device characteristics when household devices act as clients. A further architectural distinction concerns coordination (or aggregation and communication topologies), where coordinator-based FL uses a central server, hierarchical FL (HFL) inserts intermediate aggregators \citep{p1_lr_HierAVG_Liu2019-sf}, and decentralised FL (DFL) replaces the server with peer-to-peer exchange (and other decentralised topologies) \citep{lr_DFL_Lalitha2018}. These categories affect the model aggregation, communication topology, failure model, and privacy assumptions.

In the flat server-coordinated FL, a server broadcasts the current model, selected clients perform local optimisation, and the server aggregates their updates over repeated communication rounds. FedSGD aggregates updated gradients, whereas FedAvg enables multiple local iterations and computes global model by weighted aggregation of local models according to local sample size \citep{p1_intro_FL_McMahan2016}. Local multi-iterations can substantially reduce the frequency of expensive communication, while also move each client towards local optimum. However, under non-IID data, the resulting update can deviate from the global descent direction, which is so-called client drift \citep{p1_lr_SCAFFOLD_Karimireddy2020}.

Much of FL literature extends FedAvg to address statistical and systemic heterogeneities in FL, such as client drift. Statistical heterogeneity includes imbalanced label, imbalanced sample sizes and local concept drift, and the system heterogeneity concerns unequal local computations, memory, bandwidth, and connection reliability. These two heterogeneities interact, in which excluding clients with latency may save computational costs but triggers unstable convergence, biased aggregation, or strong differences between average and worst-client accuracy. To deal with these challenges, FedProx adds a proximal term that penalises deviations of local models from the current global model, while allowing clients to perform distinct amounts of local iterations \citep{p1_lr_FedProx_Li2018-ac}. SCAFFOLD uses server- and client-side control variates to correct client drift \citep{p1_lr_SCAFFOLD_Karimireddy2020}, whereas FedNova normalises local updates to address the objective inconsistency that can arise when clients perform different numbers of local steps \citep{p1_lr_FedNova_Wang2020}. Server-side adaptive methods, including FedAdagrad, FedYogi, and FedAdam, use accumulated first- and second-moment information to adjust the global update \citep{p1_lr_FedOpt_Reddi2020-hp}. These methods are not interchangeable, in which proximal regularisation limits local deviation, control variates estimate and correct it, normalisation compensates for heterogeneous local computation, and adaptive server optimisation changes how aggregate updates are incorporated. The appropriate method therefore depends on the heterogeneity and constraints. 

\begin{figure}[H]
    \centering
    \includegraphics[width=\linewidth]{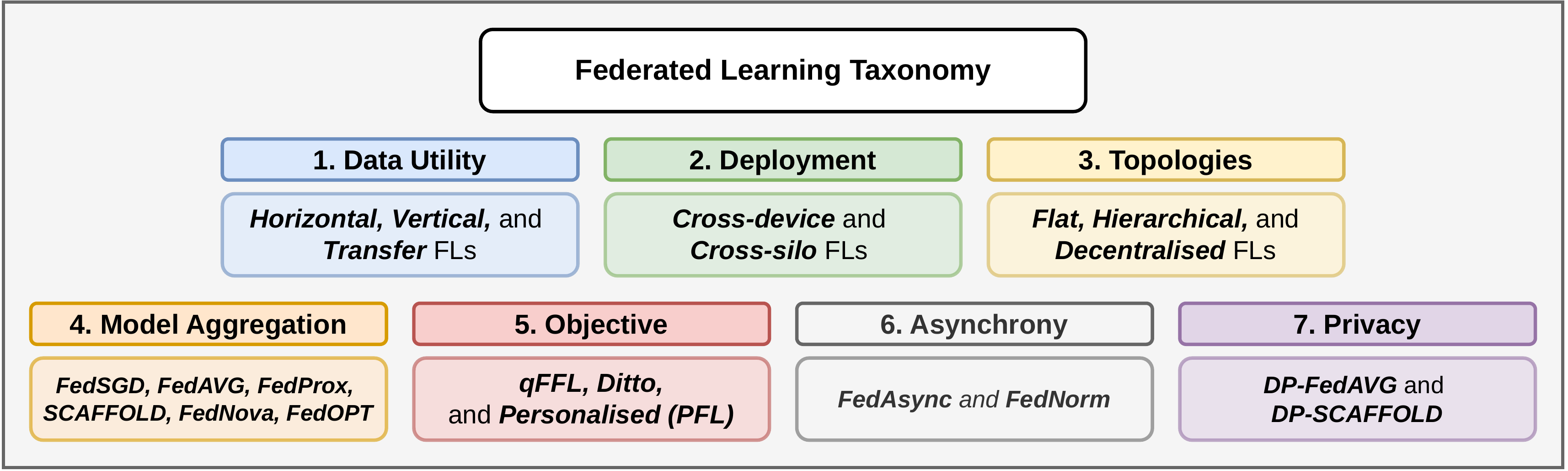}
    \caption{Taxonomy for Federated Learning.}
    \label{fig:FLtaxonomy}
\end{figure}

Existing FL literature also considers other aspects, such as fairness, asynchronous devices, and privacy concerns. Algorithms such as qFFL and Ditto aim to reduce disparities in model performance across clients \citep{p1_lr_qFFL_Li2020,p1_lr_Ditto_Li2021}.
Asynchronous methods such as FedAsync and FedNorm accommodate clients that return their updates at different times \citep{p1_lr_FedAsync_Xie2019-fc,p1_lr_FedNorm_Fekri2023-qa}. Existing FL only offers data locality, which does not mean that FL preserves clients' privacy. During federated optimisation, shared gradients or updates can reveal information about local training observations, as demonstrated by gradient-reconstruction attacks \citep{p1_lr_DLG_Zhu2019}, which indicates that FL requires formal privacy protections. Secure aggregation, differential privacy (DP), and homomorphic encryption (HE) are widely considered to be combined with or embedded into FL. Secure aggregation prevents the coordinator from inspecting individual updates while permitting recovery of their aggregate \citep{p1_lr_SecAgg_Bonawitz2017}. In addition, \citet{mcmahan2018dprlm, DP-SCAFFOLD} embedded DP into FedAvg and SCAFFOLD, respectively, proposing DP-FedAvg and DP-SCAFFOLD. DP-FedAvg combined with user-level DP mechanisms clips per-client updates and adds Gaussian noise to the aggregate. Similarly, DP-SCAFFOLD clips stochastic gradients and injects Gaussian noise during local training. Both DP-based FL methods provide formal $(\varepsilon,\delta)$-DP guarantees under their respective threat models. According to the previous discussion, Figure~\ref{fig:FLtaxonomy} summarises a taxonomy for existing federated learning splits.



In summary, none of the three learning paradigms guarantees coherent hierarchical forecasts by itself, while privacy-preserving forecasting paradigms will introduce extra privacy protections. Federated learning and privacy-preserving approaches can partially address the research problem of hierarchical time series forecasting in a multi-stakeholder system, and also highlight the remaining but most important part of the problem, that is, reconciliation.

\subsection{Forecast reconciliation}

In the current hierarchical forecasting (HF) literature, most approaches follow a two-stage framework, i.e., first forecast generation, then forecast reconciliation. Forecast reconciliation methods map base forecasts, which ignore hierarchical constraints and are directly generated by forecasting models, to constraint-respecting forecasts, i.e., the coherent forecasts \citep{p1_lr_recon_review_Athanasopoulos2024-dv}. Forecast reconciliation transforms forecasts for a collection of related series so that they satisfy the aggregation or, more generally, linear constraints obeyed by the observations; forecasts satisfying those constraints are termed \emph{coherent} \citep{p1_lr_recon_review_Athanasopoulos2024-dv}. 
Current forecast reconciliation methods can be categorised by four distinct aspects, (i) mapping (linear or non-linear); (ii) computation (centralised or distributed); (iii) constraints (cross-sectional or cross-temporal); and (iv) outputs (point forecasts or probabilistic forecast), see \citet{p1_lr_GeneralConstraints_Girolimetto2024}. We use this multidimensional view to define our objective model and to provide the structure for the discussion below.

Reconciliation can be categorised into two sets, i.e., linear and non-linear combinations. Linear combination reconciliation is further identified by single-level and optimal linear combination, whereas non-linear approaches reconcile forecasts by minimising empirical risk, treating hierarchy as a graph for Graph-based Neural Networks (GNNs), or embedding the reconciled projection into a learnable layer in deep learning models. Single-level methods are the earliest and simplest reconciliation approaches, including bottom-up (BU), top-down (TD), and middle-out (MO), in which their performance relies on base forecast at bottom, top and one-selected middle levels, respectively \citep{p1_lr_recon_review_Athanasopoulos2024-dv}. BU and TD aggregate or disaggregate time series starting from the bottom/top level, possibly following a real-life hierarchical time series generation. BU further ensures unbiasedness for coherent forecasts under the assumption of an unbiased base forecast. Single-level methods will not cause accuracy loss for the base forecast at the selected level and may improve accuracy if the accuracy at the selected level is good enough. 

Optimal combination uses base forecasts from all levels in the hierarchy. Ordinary least squares (OLS) takes the covariance matrix of base-forecast error to be proportional to the identity \citep{p1_lr_OLS_Hyndman2011-zs}. Variance-scaled weighted least squares (WLSv) uses the estimated error variances, while structure-scaled WLS (WLSs) is determined by the hierarchy \citep{p1_intro_crosssectional_recon_HYNDMAN201616,p1_lr_WLSs_ATHANASOPOULOS201760}. Minimum Trace (MinT) accounts for cross-series error covariances and minimises the trace of the reconciled error covariance \citep{p1_lr_mint1_Wickramasuriya2019TraceMinimization} and MinTss shrinks the sample covariance towards a diagonal shrinkage estimator, in which the estimator is proposed by \citet{p1_lr_MinTs_SLestimator_schaefer2005shrinkage}. Additionally, MinTs variant used here instead shrinks covariance matrix towards a scaled identity matrix, where the shrinkage estimator is form \citet{p1_lr_MinTs_LLestimator_ledoit2004wellconditioned}.

Forecast reconciliations also differ in where they are computed and which inputs are shared. Most current reconciliation methods are centralised (CR) and assume centralised access and computation to all raw data, base forecasts and errors, which triggers privacy concern in a multi-stakeholder hierarchy. However, despite the fact that distributed reconciliation (DR) is more suitable for privacy-sensitive applications than CR, DR has received far less attention. \citet{p1_lr_DistributedRecon_bai2019distributed} reformulate forecast reconciliation as a sharing problem and solve it using the alternating direction method of multipliers (ADMM), replacing centralised data collection with iterative exchanges of forecast-correction terms. The associated overhead appears modest in their small two-level experiments, in which standard and accelerated ADMM converged in approximately nine and five iterations on average, respectively. However, their distributed formulations are limited to OLS and WLS reconciliation, namely cADMM-OLS and cADMM-WLS, and are evaluated only on two-level hierarchies. Although the framework is, theoretically, extensible to larger and deeper hierarchies, \citet{p1_lr_DistributedRecon_bai2019distributed} note that an \(L\)-level hierarchy requires \(L-1\) nested ADMMs. Increasing the number of nodes and levels would therefore necessitate additional communications, synchronisation, and local optimisation, while finite-iteration implementations may also introduce convergence error. Since the study provides neither multi-level experiments nor explicit analyses of communication complexity and runtime, the practical scalability of the approach remains unclear. 

\begin{figure}[H]
    \centering
    \includegraphics[width=\linewidth]{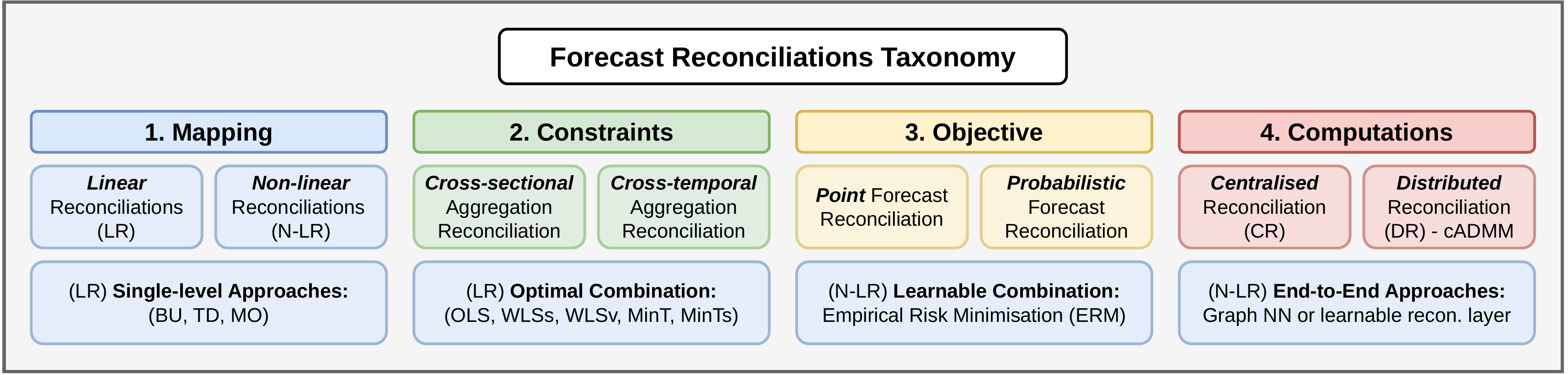}
    \caption{Taxonomy for Forecast Reconciliation.}
    \label{fig:FRtaxonomy}
\end{figure}

Figure~\ref{fig:FRtaxonomy} offers a taxonomy for existing forecast reconciliation in this work. Then, we define our proposed reconciliation method as cross-sectional and distributed reconciliation, which is also generalised across single-level and optimal-combination linear reconciliations. More broadly, combining distributed reconciliation with federated learning and privacy-preserving techniques offers a promising direction for hierarchical forecasting in multi-stakeholder systems where data are distributed across entities.

\section{Preliminaries}\label{sec:problem-formulation}
\subsection{\revision{Hierarchical Forecasting}}\label{sec:hierarchical-forecasting}

Consider an HTS containing $n$ series, of which $n_b$ are at the bottom level. Let $\mathbf{y}_t\in\mathbb{R}^{n}$ be the vector of all observations at time $t$, and let $\mathbf{b}_t\in\mathbb{R}^{n_b}$ be the vector of bottom-level observations. The hierarchy is represented by the summing matrix $\mathbf{S}$ (or, equivalently, the constraints $\mathbf{A}$),
\begin{equation}
\mathbf{S}=
\begin{bmatrix}
\mathbf{A}\\
\mathbf{I}_{n_b}
\end{bmatrix}
\in\mathbb{R}^{n\times n_b},
\qquad
\mathbf{y}_t=\mathbf{S}\mathbf{b}_t,
\label{eq:hierarchy}
\end{equation}
where $\mathbf{A}$ maps bottom-level series to the upper levels. For forecast origin $t$ and horizon $h$, let $\hat{\mathbf{y}}_{t+h|t}$ denote the vector of base forecasts and $\tilde{\mathbf{y}}_{t+h|t}$ the reconciled, i.e., coherent, forecasts. A forecast is coherent if $\tilde{\mathbf{y}}_{t+h|t}=\mathbf{S}\tilde{\mathbf{b}}_{t+h|t}$. Under a linear reconciliation method $m$,
\begin{equation}
\tilde{\mathbf{y}}^{(m)}_{t+h|t}
=\mathbf{P}^{(m)}_h\hat{\mathbf{y}}_{t+h|t}
=\mathbf{S}\mathbf{G}^{(m)}_h\hat{\mathbf{y}}_{t+h|t},
\label{eq:linear-reconciliation}
\end{equation}
where $\mathbf{G}^{(m)}_h\in\mathbb{R}^{n_b\times n}$ maps all base forecasts to the bottom level and $\mathbf{P}^{(m)}_h=\mathbf{S}\mathbf{G}^{(m)}_h\in\mathbb{R}^{n\times n}$ is the full reconciliation matrix. For optimal combination reconciliation methods, the mapping matrix $\mathbf{G}$ has the closed-form solution, as follows, \\
\begin{equation}
\mathbf{G}^{(m)}_h=
\left(\mathbf{S}^{\top}(\mathbf{W}^{(m)}_h)^{-1}\mathbf{S}\right)^{-1}
\mathbf{S}^{\top}(\mathbf{W}^{(m)}_h)^{-1},
\label{eq:error-covariance}
\end{equation}
where $\mathbf{W}^{(m)}_h$ estimates the covariance matrix of the $h$-step base forecast errors. OLS, WLSv, and MinT differ primarily in the specification of this matrix. Table~\ref{tab:reconciliation-w-estimators} summarises commonly used specifications for $\mathbf{W}^{(m)}_h$.

\begin{table}[H]
\centering
\small
\begin{threeparttable}
\caption{Forecast reconciliation methods and their residual-covariance specifications.}
\label{tab:reconciliation-w-estimators}
\begin{tabular}{lc}
\toprule
\textbf{Method $m$} & \textbf{Specification of $\mathbf{W}_{h}^{(m)}$} \\
\midrule
OLS \citep{p1_lr_OLS_Hyndman2011-zs} & $\mathbf{I}_{n}$ \\
WLSv \citep{p1_intro_crosssectional_recon_HYNDMAN201616} & $\operatorname{Diag}(\hat{\mathbf{W}}_h)$ \\
WLSs \citep{p1_lr_WLSs_ATHANASOPOULOS201760} & $\operatorname{Diag}(\mathbf{S}\mathbf{1}_{n_b})$ \\
MinTc \citep{p1_lr_mint1_Wickramasuriya2019TraceMinimization} & $\hat{\mathbf{W}}_h$ \\
MinTss \citep{p1_lr_mint1_Wickramasuriya2019TraceMinimization} & $\lambda\operatorname{Diag}(\hat{\mathbf{W}}_h)+(1-\lambda)\hat{\mathbf{W}}_h$ \\
MinTs \citep{p1_lr_MinTs_LLestimator_ledoit2004wellconditioned} & $\lambda\mu_h\mathbf{I}_n+(1-\lambda)\hat{\mathbf{W}}_h$ \\ 
\bottomrule
\end{tabular}
\begin{tablenotes}[flushleft]
\footnotesize
\item[] MinTss uses a diagonal shrinkage target \citep{p1_lr_MinTs_SLestimator_schaefer2005shrinkage}, whereas MinTs uses a scaled identity target by \citep{p1_lr_MinTs_LLestimator_ledoit2004wellconditioned}.
\end{tablenotes}
\end{threeparttable}
\end{table}

\subsection{\revision{Federated Learning}}\label{sec:federated-learning}

\revision{This study uses federated averaging (FedAvg) to train a shared forecasting model while keeping training data local \citep{p1_intro_FL_McMahan2016}. The cloud initialises the global model and broadcasts its parameters $\theta^{(r-1)}$ to selected clients at each round $r$. Each client $k\in\mathcal{K}_r$ trains on $D_k^{(\mathrm{tr})}$ for $E$ epochs and returns the updated parameters $\theta_k^{(r)}$. The cloud then aggregates them by sample-size-weighted averaging:}
\begin{equation}
\theta^{(r)}
=
\sum_{k\in\mathcal{K}_r}
\frac{N_k}{\sum_{\ell\in\mathcal{K}_r}N_\ell}
\theta_k^{(r)}.
\label{eq:fedavg}
\end{equation}
\revision{Here $N_k$ is the number of local training windows at client $k$.} Each forecast owner uses the final model $\theta^\star$ to generate base forecasts locally. The cloud does not receive raw observations or base forecasts. \revision{Note that each client retains its observations and local computation within its own trust boundary and the aggregation server receives individual model updates and broadcasts the global parameters. Since shared updates can reveal information about local observations, keeping observations local alone does not provide a formal privacy guarantee \citep{p1_lr_DLG_Zhu2019}.}

\subsection{Differential Privacy}\label{sec:threat-model}

To provide formal privacy guarantee, \revision{Differential privacy (DP) protects privacy by injecting noise into the released information, which requires similar output distributions for adjacent inputs and differs only in that information \citep{dwork2014algorithmic}. Formally, a randomised mechanism $\mathcal M$ satisfies $(\varepsilon,\delta)$-DP if, for all adjacent inputs $x\simeq x'$ and all measurable sets of outputs $O$,}
\begin{equation}
\Pr[\mathcal M(x)\in O]\leq e^{\varepsilon}\Pr[\mathcal M(x')\in O]+\delta.
\label{eq:general-dp-definition}
\end{equation}
\revision{The parameter $\varepsilon$ controls how closely the output distributions must match, while $\delta$ allows a small additive relaxation of this requirement. When $\delta=0$, the mechanism satisfies pure $\varepsilon$-DP.} \revision{Furthermore, DP can be implemented under different trust models. In central DP, a trusted server receives the inputs and applies the privacy mechanism before releasing a result. In local DP (LDP), each owner applies the mechanism to its own input before transmission, so the server receives only the randomised data \citep{near2025dp}.} Privacy parameters are comparable only when their protected units, released outputs, and trust assumptions are also specified \citep{near2025dp}. \revision{Depending on the adjacency relation in Equation~\eqref{eq:general-dp-definition}, three privacy notions can be distinguished:}
\begin{itemize}
    \item \emph{Event--level privacy}: series $x$ and series $x'$ differ in one protected coordinate, such as one observation, residual, or forecast. For example, DP-SGD protects one individual training sample during model optimisation.
    \item \emph{$\omega$-event privacy}: $x$ and $x'$ may differ at any events within one contiguous window of at most $\omega$ time points. Thus, the $\omega$-event DP protects a short episode rather than an isolated timestamp, and repeated overlapping releases require an appropriate streaming composition analysis \citep{kellaris2014event}.
    \item \emph{User--level privacy}: $x$ and $x'$ differ in all records or the complete model update contributed by one client. One example in federated algorithm is DP-FedAvg \citep{mcmahan2018dprlm}.
\end{itemize}

\section{Proposed Framework}\label{sec:proposed-framework}
\subsection{Federated Hierarchical Forecasting}

\begin{figure}[H]
    \centering
    \includegraphics[width=\linewidth]{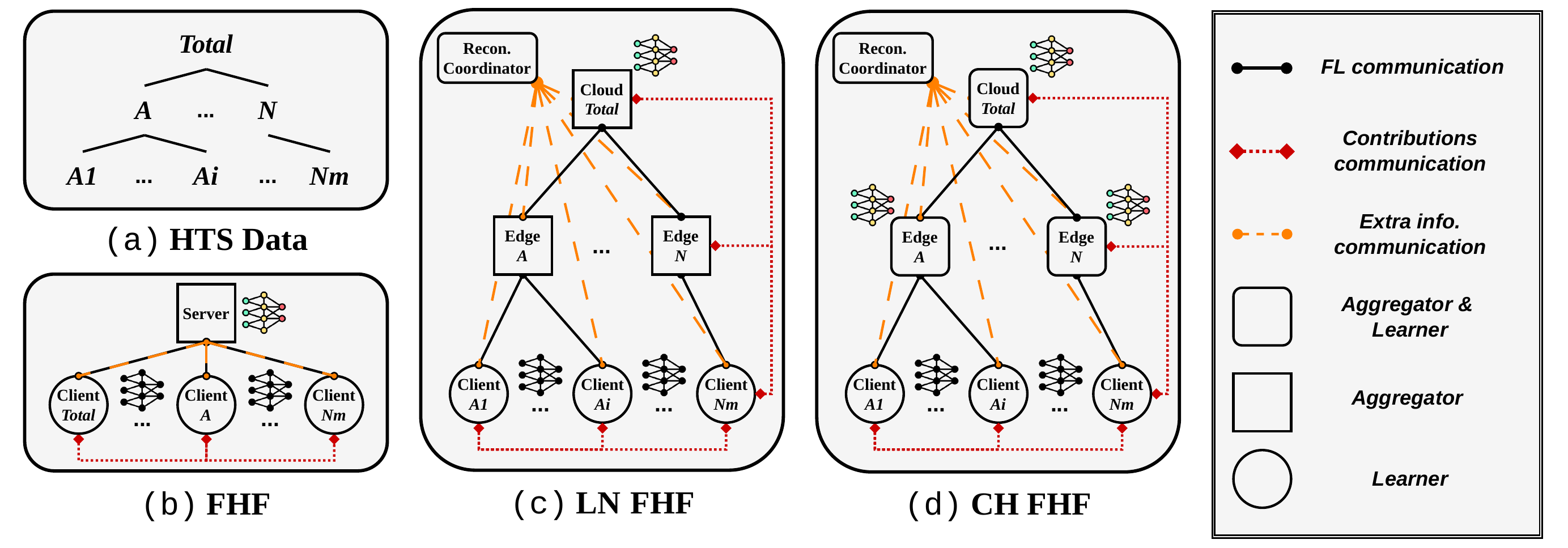}
    \caption{Training and communication topologies of the three federated learning architectures examined in this study, illustrating their respective model training and communication workflows.}
    \label{fig:training-architectures}
\end{figure}
\begin{figure}[H]
    \centering
    \includegraphics[width=0.9\linewidth]{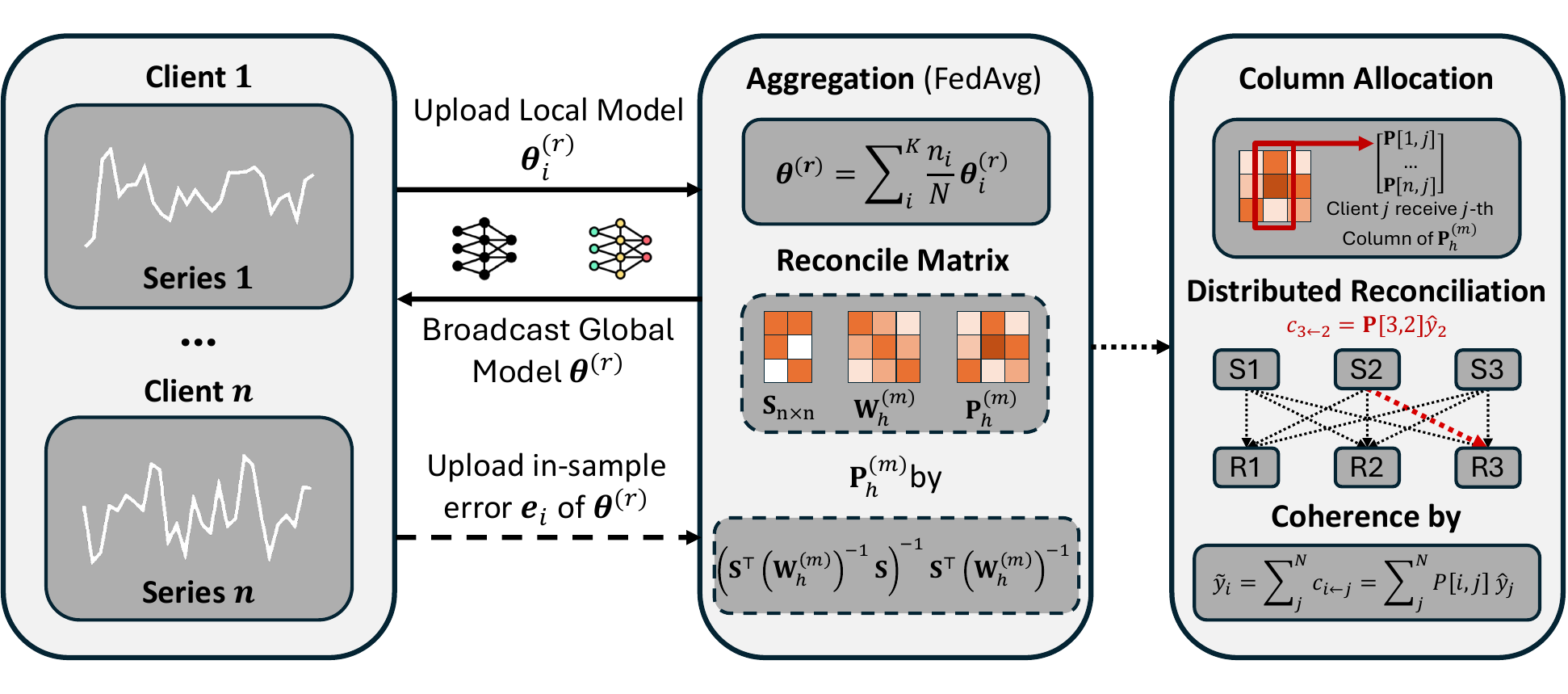}
    \caption{Federated Hierarchical Forecasting combines federated model training with distributed reconciliation. ``\textit{S1}'' and ``\textit{R1}'' denote ``\textit{Sender 1}'' and ``\textit{Recipient 1}'', respectively.} 
    \label{fig:generalFHF_workflow}
\end{figure}

The proposed FHF has two stages, that is, federated optimisation and distributed forecast reconciliation. Figure~\ref{fig:training-architectures} situates the three federated training architectures examined in this study, i.e., flat FHF, the leaf nodes hierarchy-aligned variant (LN--FHF), and the completely hierarchical variant (CH--FHF). Figure~\ref{fig:generalFHF_workflow} presents the two-stage FHF workflow in detail.

Flat FHF uses FedAvg without reflecting the aggregation structure in its communication topology. We therefore examine two variants inspired by the cloud--edge--client aggregation \citet{p1_lr_HierAVG_Liu2019-sf}. The leaf-node variant, Leaf-Node FHF (LN--FHF), aligns model aggregation with the series hierarchy but trains only on bottom-level data, whereas Federated Hierarchical Forecasting with a completely hierarchical topology (CH--FHF) trains on all series across bottom-level, intermediate and top-level nodes. Because LN--FHF trains only on bottom-level series, its contrast with flat FHF reflects the training data as well as the aggregation topology, and the contrast between CH--FHF and LN--FHF reflects the additional parent-series information.

In the LN--FHF, only bottom-level nodes train local models. Upper-level nodes retain their series for generating forecasts and residuals but are excluded during federated training. These upper-level nodes receive child models, aggregate them, upload the aggregated model to their parent, and distribute updated models to their children. The aggregation topology proceeds recursively from the bottom level to the root and follows HierAvg \citep{p1_lr_HierAVG_Liu2019-sf}. Let $\operatorname{ch}(v)$ be the children of internal node $v$, and let $N_u$ be the number of bottom-level observations represented by the subtree rooted at child $u$. Node $v$ computes,
\begin{equation}
\theta_v^{(r)}
=
\sum_{u\in\operatorname{ch}(v)}
\frac{N_u}{\sum_{q\in\operatorname{ch}(v)}N_q}
\theta_u^{(r)}.
\label{eq:hff-recursive}
\end{equation}

The variant of FHF with completely hierarchical topology (CH--FHF) extends the leaf-node variant by training on the corresponding parent series at each intermediate and top-level node. In addition to aggregating child models, these nodes also train local models on their own series for model aggregation. Let $\theta_{v,\mathrm{loc}}^{(r)}$ be the update trained on the parent dataset $D_v$. Node $v$ combines this update with its child updates by,
\begin{equation}
\theta_v^{(r)} = \frac{ \alpha_v\theta_{v,\mathrm{loc}}^{(r)} +\sum_{u\in\operatorname{ch}(v)}\alpha_u\theta_u^{(r)}}{\alpha_v+\sum_{u\in\operatorname{ch}(v)}\alpha_u}.
\label{eq:hffps-recursive}
\end{equation}
The non-negative coefficient $\alpha_v$ determines the contribution of node $v$ and is set using the sample count. We refer to this aggregation as HierAvgPS, i.e., HierAvg with parent-series training. The hierarchical topology may help to mitigate client drift, because the number of edge iterations can be set separately for a parent and its children, and it is more consistent with real-world applications.

\begin{algorithm}[H]
\small
\caption{Federated Hierarchical Forecasting and its hierarchical variants (LN--FHF and CH--FHF)}
\label{alg:unified-fhf}
\begin{algorithmic}[1]
\Require Architecture $\mathcal A\in\{\text{FHF},\text{LN--FHF},\text{CH--FHF}\}$; local datasets $\{D_k\}_{k\in\mathcal K}$; ownership map $\{\mathcal O_k\}$; summing matrix $\mathbf S$; rounds $R$; local epochs $E$; horizons $H$; reconciliation methods $\mathcal M$
\State Initialise global parameters $\theta^{(0)}$
\For{$r=1,\ldots,R$}
    \State Broadcast $\theta^{(r-1)}$ through the topology specified by $\mathcal A$
    \ForAll{$k\in\mathcal K_r^{(\mathcal A)}$ \textbf{in parallel}}
        \State Train on $D_k^{(\mathrm{tr})}$ for $E$ local epochs; return $\theta_k^{(r)}$ and $N_k$ through the topology specified by $\mathcal A$
    \EndFor
    \State Compute $\theta^{(r)}$ using FedAvg~\eqref{eq:fedavg}, HierAvg~\eqref{eq:hff-recursive}, or HierAvgPS aggregation~\eqref{eq:hffps-recursive}, according to $\mathcal A$
    \State Stop if the early-stopping criteria are satisfied
\EndFor
\State Set the final global model to $\theta^\star$
\For{$h=1,\ldots,H$}
    \ForAll{clients $i\in\mathcal K$ \textbf{in parallel}}
        \State Generate base forecasts for client $i$ and compute residuals for horizon $h$
    \EndFor
    \ForAll{$m\in\mathcal{M}$}
        \State Build hierarchy $\mathbf S$, estimate residual covariance $\mathbf W_h^{(m)}$, and compute reconciliation matrix $\mathbf P_h^{(m)}$
        \ForAll{clients $i$ \textbf{in parallel}}
            \State Receive $\mathbf P_h^{(m)}[:,i]$, compute $c^{(m)}_{j\leftarrow i,t,h}=P_h^{(m)}[j,i]\hat y_{i,t+h|t}$, and send $c^{(m)}_{j\leftarrow i,t,h}$ to client $j$
        \EndFor
        \ForAll{recipients $j$ \textbf{in parallel}}
            \State $\tilde y^{(m)}_{j,t+h|t}\gets\sum_{i=1}^{n}c^{(m)}_{j\leftarrow i,t,h}$
        \EndFor
    \EndFor
\EndFor
\State \Return coherent forecasts for each series owner
\end{algorithmic}
\end{algorithm}

In flat FHF, the cloud aggregates client model updates and can also act as the coordinator for reconciliation. In the hierarchical variants, intermediate nodes and the cloud aggregate model updates through the training topology, and a coordinator constructs the reconciliation matrix and distributes its columns to clients. The framework assumes that the summing matrix is known to the coordinator, clients can compute local residuals, and the coordinator can estimate the selected covariance matrix and construct the reconciliation matrix. Clients must also be able to exchange reconciliation contributions with the relevant recipients. These assumptions define the required operations. All three training architectures use the same distributed reconciliation procedure after base forecast generation. Algorithm~\ref{alg:unified-fhf} summarises the two-stage framework and its training variants.

The first stage learns a shared forecasting model while observations remain local. The second stage decomposes the matrix product $\tilde{\mathbf{y}}=\mathbf{P}^{(m)}_{h}\hat{\mathbf{y}}$ by assigning each column of $\mathbf{P}^{(m)}_{h}$ to the owner of the corresponding base forecast. Forecast owners retain their base forecasts and jointly apply the operator through weighted contributions and distributed summation. The same reconciliation stage follows FHF and both hierarchical training variants.

After federated training, each client generates base forecasts and computes in-sample residuals locally for each horizon $h$. The coordinator (or server) uses the residual information shared by the owners to estimate $\mathbf{W}^{(m)}_h$ when required by method $m$, then constructs $\mathbf{P}^{(m)}_h=\mathbf{S}\mathbf{G}^{(m)}_h$ and sends column $\mathbf{P}^{(m)}_h[:,i]$ only to the owner of series $i$. For each recipient $j$, owner $i$ multiplies the coefficient $P^{(m)}_h[j,i]$ by its local base forecast $\hat y_{i,t+h|t}$ to obtain the scalar contribution $c^{(m)}_{j\leftarrow i,t,h}$ and sends this contribution to recipient $j$. Each recipient sums the received contributions to obtain a coherent forecast $\tilde y^{(m)}_{j,t+h|t}$.
\begin{equation}
\tilde y^{(m)}_{j,t+h|t}
=\sum_{i=1}^{n}c^{(m)}_{j\leftarrow i,t,h}
=\sum_{i=1}^{n}P^{(m)}_h[j,i]\hat y_{i,t+h|t}, \quad \text{where} \quad c^{(m)}_{j\leftarrow i,t,h}
=P^{(m)}_h[j,i]\hat y_{i,t+h|t}.
\label{eq:cwdr-contribution}
\end{equation}

\paragraph{Proposition 1 (\text{Exactness and Coherence}).}
Fix a horizon $h$ and a reconciliation method $m$. Suppose that $\mathbf{P}^{(m)}_h=\mathbf{S}\mathbf{G}^{(m)}_h$ is a valid linear reconciliation operator. Suppose also that each contribution in Equation~\eqref{eq:cwdr-contribution} is delivered once to its intended recipient. The distributed reconciliation then returns the same result as centralised linear reconciliation, and the result is coherent.

\begin{proof}
For recipient $j$, Equation~\eqref{eq:cwdr-contribution} is the $j$th component of $\mathbf{P}^{(m)}_h\hat{\mathbf{y}}_{t+h|t}$. Stacking the outputs of all recipients gives,
\[
\tilde{\mathbf{y}}^{(m)}_{t+h|t}
=\left[\sum_{i=1}^{n}c^{(m)}_{j\leftarrow i,t,h}\right]_{j=1}^{n}
=\left[\sum_{i=1}^{n}P^{(m)}_h[j,i]\hat y_{i,t+h|t}\right]_{j=1}^{n}
=\mathbf{P}^{(m)}_h\hat{\mathbf{y}}_{t+h|t}
=\mathbf{S}\mathbf{G}^{(m)}_h\hat{\mathbf{y}}_{t+h|t}.
\]
The distributed reconciliation procedure therefore computes the same matrix--vector product as centralised reconciliation. In simulated experiment, the implementation checks this identity numerically. The maximum absolute difference between the distributed and the centralised reconciled forecasts is below $10^{-8}$ for every node and method. 
\end{proof}

Each client receives only its allocated column, so recipient $j$ receives the contribution $c^{(m)}_{j\leftarrow i,t,h}$ but not the coefficient $P^{(m)}_h[j,i]$. This separation limits direct recovery of the sender's base forecast only when the coefficient cannot be inferred. For BU, OLS and WLSs, $\mathbf P$ depends only on $\mathbf S$. The $\mathbf P_{\mathrm{OLS}}=\mathbf S(\mathbf S^\top\mathbf S)^{-1}\mathbf S^\top$ is symmetric, and BU coefficients are 0 or 1, so a parent directly receives its children's base forecasts. If $\mathbf S$ is known to clients, these coefficients are public. For WLSv and MinTs, $\mathbf P$ also depends on the residual covariance and is generally asymmetric, so the coefficients are not public. In either case the separation is not a formal privacy guarantee. \revision{Section~\ref{sec:privacy-preserving-fhf} describes privacy mechanisms for the information released during training and reconciliation.}

The experiments are executed on one computing system and therefore do not provide meaningful network-time measurements. Protocol costs can nevertheless be quantified from the reconciliation matrix. Let $z_m=\operatorname{nnz}(\mathbf P_h^{(m)})$, where $\operatorname{nnz}$ represents number of non-zero elements in the reconciliation matrix.  For each method and horizon, the coordinator sends $z_m$ non-zero coefficients to the corresponding forecast owners during setup. Then, the owners generate $z_m$ non-zero scalar contributions and send each contribution from the owner of the input series to the owner of the corresponding recipient series. Contributions for which the sender and recipient series have the same owner are aggregated locally and require no transmission. More precisely, if $\operatorname{owner}(i)$ denotes the client that owns series $i$, the number of scalar contributions transmitted between distinct clients is,
\[
z_m^{\mathrm{net}}
=
\#\left\{(j,i):P_h^{(m)}[j,i]\neq0,\ \operatorname{owner}(i)\neq\operatorname{owner}(j)\right\}
\leq z_m.
\]
Thus, the cross-client communication cost is $O(z_m^{\mathrm{net}})$ and is bounded by $O(z_m)$, while the total multiplication and summation cost is $O(z_m)$. In the one-series-per-client case, $z_m^{\mathrm{net}}$ excludes non-zero diagonal entries of $\mathbf P_h^{(m)}$. A dense reconciliation matrix has $z_m=n^2$ and at most $n(n-1)$ cross-client contributions per forecast origin. If the $f$MinTs and $f$WLSv matrices are dense, AusGrid2013 ($n=360$) requires $360\times359=129{,}240$ cross-client scalar contributions per forecast origin and horizon, and GEF2017 ($n=10$) requires 90. Compared to $f$BU, only 558 and 11 are required, respectively. Note that the costs will be reduced when multiple series are held per client, or the reconciliation matrix is sparse or block-structured.

\subsection{Privacy-Preserving Hierarchical Forecasting}
\label{sec:discussion}
\label{sec:privacy-preserving-fhf}
\label{sec:dp-fedavg}
In FHF, each client owns one series and keeps its observations and base forecasts locally. During training, clients send model updates to the cloud in flat FHF or to parent aggregators in the hierarchical variants. During reconciliation, clients send residual information to the coordinator when required. The coordinator distributes the columns of the reconciliation matrix, which clients use to compute and exchange forecast contributions. Although observations and base forecasts remain local, the messages exchanged during training and reconciliation can reveal information about them. We assume honest-but-curious participants who follow the protocol and do not collude, and a reconciliation coordinator separate from the owner of the root series. To limit disclosure through these exchanges, Privacy-Preserving Hierarchical Forecasting (PPHF) incorporates differential privacy into federated aggregation and reconciliation.

Privacy-Preserving Hierarchical Forecasting (PPHF) attempts to provide formal privacy protection for FHF by combining Differential Privacy (DP). 
According to the definitions and threat model, DP can be applied at three stages of FHF: federated aggregation, residual covariance estimation, and communication of forecast contributions. The main text focuses on private federated aggregation. Local DP mechanisms for residuals and for base forecasts, together with their settings and results, are given in Appendices~\ref{app:multiscale-residual-covariance} and~\ref{app:private-base-forecast-cwdr-illustration}. The three mechanisms protect different units, so their budgets should not be added unless a common adjacency relation is first specified. If a deployment requires one end-to-end guarantee, repeated DP releases can be bounded by sequential composition, approximate-DP releases can use advanced composition, and Gaussian mechanisms can be accumulated in RDP before conversion to a final $(\varepsilon,\delta)$ guarantee.

\revision{The DP-FedAvg mechanism protects one client's complete contribution to the aggregated model by federated training.} Under full participation, in communication round $r$, all $K$ clients receive the global model $\boldsymbol\theta^{(r-1)}$, train locally, clip their full model increments, and upload only the clipped increments. The server aggregates these increments and adds a single Gaussian perturbation:
\begin{align}
\bar{\Delta}_k^{(r)}
=\frac{\Delta_k^{(r)}}{\max\!\left\{1,\|\Delta_k^{(r)}\|_2/C\right\}}, \quad \text{and} \quad
\boldsymbol\theta^{(r)}
=\boldsymbol\theta^{(r-1)}+\sum_{k=1}^K\alpha_k\bar{\Delta}_k^{(r)}+\mathbf z^{(r)}.
\label{eq:dp-fedavg-central-mechanism}
\end{align}
Here $k\in\{1,\ldots,K\}$ indexes a client, $\boldsymbol\theta^{(r-1)}\in\mathbb R^d$ contains the $d$ global model parameters, and $\boldsymbol\theta_k^{(r)}$ is client $k$'s locally trained model. The full model increment is $\Delta_k^{(r)}=\boldsymbol\theta_k^{(r)}-\boldsymbol\theta^{(r-1)}$, and $\bar{\Delta}_k^{(r)}$ is its clipped version. The Euclidean norm $\|\cdot\|_2$ and fixed clipping bound $C>0$ ensure $\|\bar{\Delta}_k^{(r)}\|_2\leq C$. The non-negative, fixed public aggregation weights satisfy $\sum_k\alpha_k=1$: uniform averaging uses $\alpha_k=1/K$, while public sample-count weighting uses $\alpha_k=N_k/\sum_{j=1}^K N_j$, where $N_k$ is the number of local training windows. Finally, $a=\max_k\alpha_k$, $\sigma>0$ is the Gaussian noise multiplier, and $\mathbf I_d$ is the $d$-dimensional identity matrix. Then, we have the distribution for noise $\mathbf z^{(r)}\sim\mathcal N\!\left(\mathbf0,\sigma^2 C^2a^2\mathbf I_d\right)$. Under uniform averaging, the aggregated noise standard deviation is $s_{\mathrm{agg}}=\sigma C/K$. DP-FedAvg in this paper follows the user-level DP-FedAvg approach of \citet{mcmahan2018dprlm}, with full participation and a fixed clipping bound applied to the complete model increment. \citet{mcmahan2018dprlm} uses client sampling and also considers capped weights and per-layer clipping. \citet{geyer2017client} similarly perturb aggregated clipped client updates, but use client sampling and a round-wise median clipping threshold. Tables~\ref{tab:dp-fedavg-main} and~\ref{tab:dp-fedavg-sweep} use full participation ($q=1$) and Figure~\ref{fig:dp-sampling-privacy-utility} use partial participation and fixed-size sampling without replacement, with the corresponding privacy accounting described in Appendix~\ref{app:dp-fedavg-sampling-settings}. Gaussian privacy losses are composed across rounds using R\'enyi differential privacy (RDP) and then converted to an $(\varepsilon,\delta)$ bound \citep{mironov2017rdp}. Appendix~\ref{app:dp-fedavg-rdp-accounting} provides the accounting formula and finite order grid. The reported privacy budget $\varepsilon$, at the specified $\delta$, bounds the cumulative privacy loss for any single node client across all communication rounds of one configured run. For the full participation runs, the protected change replaces a single client's complete training contribution by zero in every round, with the client slot, aggregation weight, and all other clients' inputs held fixed. The guarantee applies to the released global models and holds for every node client individually.

\section{Evaluations}\label{sec:methodology}

\subsection{Datasets and hierarchy construction}

Two public electricity-demand datasets, i.e., GEF2017 and AusGrid2013, with different time granularities and hierarchical structures are evaluated. GEF2017 provides a compact regional hierarchy with approximately 14 years of hourly observations, whereas AusGrid2013 provides a substantially wider customer-level hierarchy with one year of half-hourly observations. Table~\ref{tab:dataset_hierarchy} reports the structure and number of observations for each hierarchy. 

\begin{table}[H]
\centering
\begin{threeparttable}
\caption{\normalsize Structure and coverage of the GEF2017 and AusGrid2013 general-consumption hierarchies.}
\label{tab:dataset_hierarchy}
\scriptsize
\setlength{\tabcolsep}{3.5pt}
\renewcommand{\arraystretch}{1.06}

\begin{tabular*}{\textwidth}{@{\extracolsep{\fill}}lcp{0.57\textwidth}r@{}}
\toprule
\textbf{Level} & \textbf{Series} & \textbf{Description} & \textbf{Observations} \\
\midrule
\multicolumn{4}{l}{\textbf{GEF2017}} \\
\midrule
Total & 1 & Total load of the ISO New England area & 124,171 \\
States & 6 & ME, NH, VT, CT, RI, and MASS & 745,026 \\
Zones & 3 & SEMASS, WCMASS, and NEMASSBOST & 372,513 \\
\midrule
\multicolumn{4}{l}{\textbf{AusGrid2013}} \\
\midrule
Total GC & 1 & Total general consumption of the greater Sydney area & 17,520 \\
Postcode & 100 & 60 multi-customer aggregates and 40 terminal single-customer postcodes & 1,752,000 \\
Customer & 259 & Customer nodes below multi-customer postcode aggregates & 4,537,680 \\
\bottomrule
\end{tabular*}
\begin{tablenotes}[flushleft]
\footnotesize
\item[] \textit{Note:} This table describes the hierarchy by actual meaning of nodes. Accuracy tables group nodes by their role in the hierarchy, i.e. root (L1), aggregated or intermediate (L2), and leaf or terminal (L3).
\end{tablenotes}
\end{threeparttable}
\end{table}

The GEF2017 dataset contains load data from the 2017 Global Energy Forecasting Competition and was originally supplied by ISO New England \citep{hong2019gefcom2017}, which contains 124,171 hourly electricity-demand observations, measured in MW, for each series between 1 March 2003 and 30 April 2017. The GEF2017 hierarchy comprises ten series. TOTAL represents aggregate demand of ISO New England. The second level, i.e., States, consists of Maine (ME), New Hampshire (NH), Vermont (VT), Connecticut (CT), Rhode Island (RI), and Massachusetts (MASS). Massachusetts is further disaggregated into Southeast Massachusetts (SEMASS), Western/Central Massachusetts (WCMASS), and Northeast Massachusetts/Boston (NEMASSBOST). The competition also provides other variables, but the present experiments construct the forecasting inputs from the load histories. 

The second dataset, AusGrid2013, is built from Ausgrid's Solar Home Electricity Data \citep{ausgrid_solar_home_data}. The original Ausgrid2013 dataset contains half-hourly readings for 300 residential customers with gross-metered rooftop photovoltaic (PV) in the greater Sydney area and covers the period from 1 July 2010 to 30 June 2013. The released records distinguish general consumption (GC), controlled-load consumption, and photovoltaic generation. This paper uses the GC channel from 1 July 2012 to 30 June 2013 and excludes the other two channels. Note that 299 customer records are retained over 17,520 half-hourly periods and grouped according to their recorded postcodes, and one customer is excluded because its record length differs from the others. We construct an unbalanced 360-series hierarchy comprising one system total, 100 postcode nodes, and 259 customer nodes below multi-customer postcodes. The 40 single-customer postcode nodes are terminal and join the 259 customer nodes at the bottom evaluation level. Each non-terminal postcode series is the sum of its child customer series, and the system total is the sum of all 100 postcode series.

\begin{figure}[ht]
    \centering
    \includegraphics[width=\linewidth]{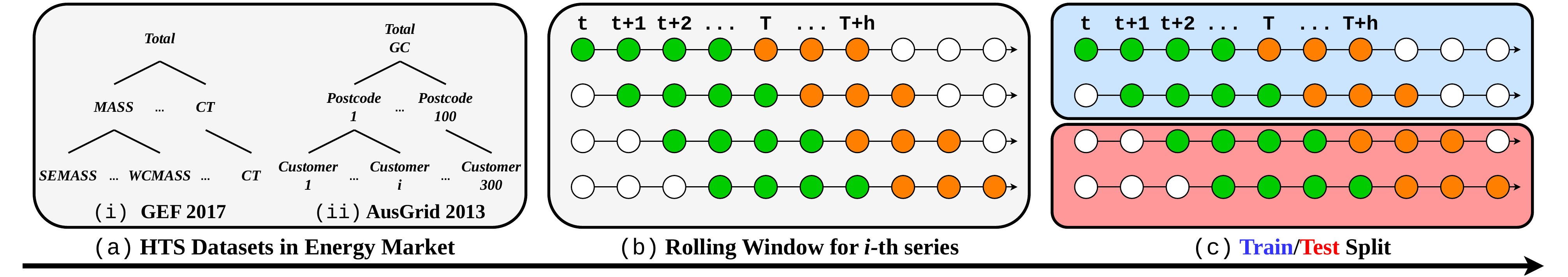}
    \caption{Dataset preparation: (a) the hierarchies of GEF2017 and AusGrid2013; (b) rolling-window construction for an individual series; and (c) chronological split of training and test observations.}
    \label{fig:dataset-hierarchies}
\end{figure}

Figure~\ref{fig:dataset-hierarchies} summarises the hierarchy generation and data preprocessing. Both datasets use the same preprocessing pipeline. In GEF2017, states without zonal disaggregation are treated as terminal state nodes. For AusGrid2013, customer readings are grouped by postcode and aggregated at each time point to obtain postcode-level series, which are then aggregated to obtain total general consumption. This bottom-up construction ensures that the observed series satisfy the aggregation constraints.

A rolling window is employed to convert each series into input--target pairs. Every input contains the preceding 48 observations. This corresponds to two days of hourly observations for GEF2017 and one day of half-hourly observations for AusGrid2013. GEF2017 uses forecast-window lengths $H\in\{1,3,6\}$, with each configuration forecasting all leads $h=1,\ldots,H$ hours ahead, and AusGrid2013 forecasts one half-hour ahead. The observations are then divided chronologically into training (80\%) and test (20\%) partitions. Overlapping observations that could cause leakage are excluded. Then, standardisation is conducted independently for each series using statistics estimated from its training partition and applied to the corresponding test inputs. After forecasting, forecasts are transformed back to their original scale before evaluating accuracy and coherence.

\subsection{Forecasting models and reconciliation}

The base forecaster is a long short-term memory (LSTM) network, selected for its capacity to represent nonlinear temporal dependence while retaining a common model specification across all series. The network utilised in this work contains two recurrent layers with 64 hidden units per layer and a dropout rate of 0.1. The recurrent representation produced by the final LSTM layer is passed to a fully connected output layer whose dimension corresponds to the required forecast horizons.

\begin{table}[ht]
\centering
\small
\begin{threeparttable}
\caption{Forecasting model and implementation settings.}
\label{tab:forecasting-configuration}
\begin{tabular}{ll}
\toprule
\textbf{Configuration} & \textbf{Value} \\
\midrule
Input size & 48 observations \\
LSTM architecture & 2 recurrent layers and 64 hidden units per layer \\
Dropout rate & 0.1 \\
Loss function & Mean squared error \\
Optimiser & Adam \\
Learning rate & 0.001 \\
Batch size & 256 \\
Communication rounds $R$ & 100 \\
Local epochs $E$ & 1 \\
Edge aggregations per round (LN/CH--FHF) & 1 \\
Random seed & 42 \\
Computing device & NVIDIA GeForce RTX 4070 Super \\
\bottomrule
\end{tabular}
\end{threeparttable}
\end{table}

Model parameters are estimated by minimising mean squared error with the Adam optimiser. All compared methods use the settings in Table~\ref{tab:forecasting-configuration} and the same initialisation. Bottom-up (BU), WLSv and MinTs are used for the non-private experiments, and all reconciliations are computed by the proposed distributed framework and denoted by the prefix `$f$'. The experimental settings for the three differential privacy mechanisms are detailed in Appendices~\ref{app:dp-fedavg-rdp-accounting}, \ref{app:multiscale-residual-covariance} and~\ref{app:private-base-forecast-cwdr-illustration}. Note that, for $f$MinTs method, we adopt the linear shrinkage estimator by \citet{p1_lr_MinTs_LLestimator_ledoit2004wellconditioned} with a scaled-identity target, rather than the diagonal-target shrinkage of \citet{p1_lr_mint1_Wickramasuriya2019TraceMinimization}, which is a built-in method of \texttt{scikit-learn} package in Python. Other packages in Python, such as \texttt{PyTorch}, \texttt{Numpy} and \texttt{Matplotlib}, are used for building forecasting model, computing and visualisation.


\subsection{Evaluation metrics and statistical comparisons}

Forecasting performance is evaluated from two complementary perspectives, i.e., accuracy and incoherence. Accuracy measures the deviation between forecasts and actual demand, whereas coherence measures the extent to which forecasts satisfy the aggregation constraints. Let $e_{i,\tau}=y_{i,\tau}-\hat y_{i,\tau}$ denote the $\tau$th test error for series $i$, let $Q_i$ be the number of test forecasts, let $T_i$ be the length of training observations, and let $\varsigma_i$ denote the lag used by the naive scaling benchmark. Mean absolute scaled error (MASE) and root mean squared scaled error (RMSSE) are defined as
\begin{equation}
\operatorname{MASE}_i
=
\frac{Q_i^{-1}\sum_{\tau=1}^{Q_i}|e_{i,\tau}|}
{(T_i-\varsigma_i)^{-1}\sum_{t=\varsigma_i+1}^{T_i}|y_{i,t}-y_{i,t-\varsigma_i}|},
\label{eq:mase}
\end{equation}
and
\begin{equation}
\operatorname{RMSSE}_i
=
\sqrt{
\frac{Q_i^{-1}\sum_{\tau=1}^{Q_i}e_{i,\tau}^{2}}
{(T_i-\varsigma_i)^{-1}\sum_{t=\varsigma_i+1}^{T_i}(y_{i,t}-y_{i,t-\varsigma_i})^{2}}
}.
\label{eq:rmsse}
\end{equation}

The incoherence analysis evaluates whether federated forecasts satisfy the aggregation constraints, using mean absolute scaled incoherence (MASI) alongside MASE. Let $\mathcal P_{\ell}$ contain the parent nodes at aggregation level $\ell$, and let $\operatorname{ch}(j)$ denote the direct children of parent $j$. For each evaluated method, write its parent forecast as $\hat y_{j,\tau}$ and the sum of its direct-child forecasts as $\sum_{i\in\operatorname{ch}(j)}\hat y_{i,\tau}$. The absolute incoherence is then $|\hat y_{j,\tau}-\sum_{i\in\operatorname{ch}(j)}\hat y_{i,\tau}|$, with each reconciled method evaluated using its own reconciled forecasts. MASI normalises incoherence by a training-only naive scale that is shared across methods. It uses the same training scale as MASE, with $\varsigma_j=1$ in the experiments. The expression below gives the general form in terms of the training observations $y_{j,t}$ and lag $\varsigma_j$. Hence,  MASI at aggregated level $\ell$ is,
\begin{equation}
\operatorname{MASI}_{\ell}
=\frac{1}{|\mathcal P_{\ell}|}\sum_{j\in\mathcal P_{\ell}}
\frac{Q_j^{-1}\sum_{\tau=1}^{Q_j}\left|\hat y_{j,\tau}-\sum_{i\in\operatorname{ch}(j)}\hat y_{i,\tau}\right|}
{(T_j-\varsigma_j)^{-1}\sum_{t=\varsigma_j+1}^{T_j}|y_{j,t}-y_{j,t-\varsigma_j}|}.
\label{eq:masi}
\end{equation}
All parents have the same number of evaluated instances within a configuration, and leads 1 through $h$ receive equal weight. MASI is a dimensionless multiple of the training naive scale, with zero indicating coherence and no finite upper bound. For example, a value of 0.1 means that the discrepancy averages one tenth of the corresponding training scale after normalisation by parent. Lower MASI indicates less disagreement on this fixed scale, but does not by itself establish greater forecast accuracy.

All experiments use the one-step naive scale, $\varsigma_i=1$. Both metrics are scale-free and can therefore be compared across series with substantially different magnitudes \citep{hyndman2006accuracy}. Results are averaged by levels in the hierarchy and reported as the unweighted arithmetic mean of the corresponding series-level scores. L1 contains the root, L2 contains non-terminal nodes below the root, and L3 contains terminal nodes. This role-based convention accommodates the unbalanced hierarchies: GEF2017 has 1, 1, and 8 evaluated series at L1--L3, respectively, while AusGrid2013 has 1, 60, and 299.

Differences in forecast accuracy are examined using the multiple comparisons with the best (MCB) test. The MCB test is a rank-based approach designed to determine which forecasting methods are statistically significantly different from the best-performing method \citep{koning2005mcb}. Forecasting methods are ranked for every distinct series according to series-level MASE or RMSSE, where a lower rank indicates better performance. The ranks are averaged across series, and confidence intervals are constructed for the difference between each method and the best method. Rank ordering alone is not sufficient evidence of a statistical difference. A method is regarded as statistically indifferent to the best when its confidence interval overlaps the corresponding no-significant-difference region.

\section{Experiment Results}\label{sec:results}
\subsection{Results for FHF}

Results of FHF, LN--FHF, and CH--FHF on the 10-series GEF2017 hierarchy are reported together in Table~\ref{tab:reconciled_gef_results} across horizons $H\in\{1,3,6\}$. Unreconciled forecasts are labelled FedAvg, HierAvg, and HierAvgPS for FHF, LN--FHF, and CH--FHF, respectively. Bottom-up ($f$BU) reconciliation aggregates the bottom-level forecasts, $f$WLSv uses residual variances, and $f$MinTs uses a shrinkage estimate of the residual covariance matrix, as defined in Section~\ref{sec:problem-formulation} and mentioned in Section~\ref{sec:methodology}. The unreconciled FedAvg forecasts show increasing incoherence, i.e., naive-scaled incoherence metric MASI, with level-1 values of 0.021, 0.056, and 0.079 for $H=1,3,6$, respectively. The corresponding level-2 values are 0.017, 0.044, and 0.071. Every reconciliation method reduces MASI to zero up to numerical precision, while its accuracy effect varies by method, level, horizon, and metric. 

\begin{table}[H]
\centering
\begin{threeparttable}
\caption{\normalsize Forecast accuracy and mean absolute scaled incoherence (MASI) of FHF, LN--FHF, and CH--FHF on the 10-series GEF2017 hierarchy. Each window configuration $H=1,3,6$ averages leads $1,\ldots,H$. The \textbf{bold} and \underline{underlined} accuracy values indicate the best and second-best results within each architecture, configuration, and column, based on unrounded values.}
\label{tab:reconciled_gef_results}
\scriptsize
\setlength{\tabcolsep}{1.8pt}
\renewcommand{\arraystretch}{1.04}

\begin{tabular*}{\textwidth}{@{\extracolsep{\fill}}llcccccccc@{}}
\toprule
\multicolumn{2}{c}{\textbf{GEF2017}} & \multicolumn{3}{c}{\textbf{MASE}} & \multicolumn{3}{c}{\textbf{RMSSE}} & \multicolumn{2}{c}{\textbf{MASI}} \\
\cmidrule(lr){1-2}\cmidrule(lr){3-5}\cmidrule(lr){6-8}\cmidrule(lr){9-10}
\textbf{Window $H$} & \textbf{Method} & \textbf{L1} & \textbf{L2} & \textbf{L3} & \textbf{L1} & \textbf{L2} & \textbf{L3} & \textbf{L1} & \textbf{L2} \\
\midrule

\multicolumn{10}{l}{\textbf{Federated Hierarchical Forecasting (FHF)}} \\
\midrule
\multirow{4}{*}{$H=1$} 
& FedAvg & \textbf{0.120} & 0.147 & 0.189 & \textbf{0.124} & 0.152 & 0.192 & 0.021 & 0.017 \\
& $f$BU     & 0.123 & 0.148 & 0.189 & 0.127 & 0.153 & 0.192 & 0.000 & 0.000 \\
& $f$MinTs  & \underline{0.121} & \textbf{0.146} & \textbf{0.187} & \underline{0.124} & \textbf{0.152} & \textbf{0.190} & 0.000 & 0.000 \\
& $f$WLSv   & 0.122 & \underline{0.147} & \underline{0.188} & 0.125 & \underline{0.152} & \underline{0.192} & 0.000 & 0.000 \\
\cmidrule(l){1-10}

\multirow{4}{*}{$H=3$} 
& FedAvg & \textbf{0.253} & \underline{0.314} & 0.377 & \textbf{0.278} & 0.348 & 0.408 & 0.056 & 0.044 \\
& $f$BU     & 0.270 & 0.322 & 0.377 & 0.297 & 0.356 & 0.408 & 0.000 & 0.000 \\
& $f$MinTs  & \underline{0.254} & \textbf{0.306} & \textbf{0.368} & \underline{0.278} & \textbf{0.338} & \textbf{0.396} & 0.000 & 0.000 \\
& $f$WLSv   & 0.263 & 0.315 & \underline{0.373} & 0.289 & \underline{0.348} & \underline{0.404} & 0.000 & 0.000 \\
\cmidrule(l){1-10}

\multirow{4}{*}{$H=6$} 
& FedAvg & \underline{0.400} & \underline{0.492} & 0.575 & \underline{0.441} & \underline{0.546} & 0.626 & 0.079 & 0.071 \\
& $f$BU     & 0.424 & 0.505 & 0.575 & 0.465 & 0.557 & 0.626 & 0.000 & 0.000 \\
& $f$MinTs  & \textbf{0.400} & \textbf{0.479} & \textbf{0.562} & \textbf{0.441} & \textbf{0.532} & \textbf{0.610} & 0.000 & 0.000 \\
& $f$WLSv   & 0.415 & 0.494 & \underline{0.570} & 0.456 & 0.546 & \underline{0.620} & 0.000 & 0.000 \\
\midrule

\multicolumn{10}{l}{\textbf{Leaf--Node FHF (LN--FHF)}} \\
\midrule
\multirow{4}{*}{$H=1$}
& HierAvg & \textbf{0.131} & 0.160 & 0.194 & \underline{0.131} & 0.160 & 0.196 & 0.023 & 0.017 \\
& $f$BU      & 0.134 & 0.160 & 0.194 & 0.134 & 0.160 & 0.196 & 0.000 & 0.000 \\
& $f$MinTs   & \underline{0.131} & \textbf{0.158} & \textbf{0.192} & \textbf{0.131} & \textbf{0.158} & \textbf{0.193} & 0.000 & 0.000 \\
& $f$WLSv    & 0.133 & \underline{0.159} & \underline{0.194} & 0.132 & \underline{0.159} & \underline{0.195} & 0.000 & 0.000 \\
\cmidrule(l){1-10}

\multirow{4}{*}{$H=3$}
& HierAvg & \textbf{0.258} & \underline{0.320} & 0.377 & \underline{0.280} & 0.350 & 0.405 & 0.055 & 0.044 \\
& $f$BU      & 0.276 & 0.328 & 0.377 & 0.298 & 0.357 & 0.405 & 0.000 & 0.000 \\
& $f$MinTs   & \underline{0.258} & \textbf{0.311} & \textbf{0.365} & \textbf{0.280} & \textbf{0.340} & \textbf{0.391} & 0.000 & 0.000 \\
& $f$WLSv    & 0.269 & 0.321 & \underline{0.373} & 0.291 & \underline{0.350} & \underline{0.400} & 0.000 & 0.000 \\
\cmidrule(l){1-10}

\multirow{4}{*}{$H=6$}
& HierAvg & \underline{0.415} & \underline{0.513} & 0.586 & \underline{0.455} & \underline{0.565} & 0.635 & 0.084 & 0.071 \\
& $f$BU      & 0.439 & 0.526 & 0.586 & 0.478 & 0.576 & 0.635 & 0.000 & 0.000 \\
& $f$MinTs   & \textbf{0.414} & \textbf{0.499} & \textbf{0.572} & \textbf{0.454} & \textbf{0.551} & \textbf{0.619} & 0.000 & 0.000 \\
& $f$WLSv    & 0.430 & 0.514 & \underline{0.580} & 0.469 & 0.565 & \underline{0.629} & 0.000 & 0.000 \\
\midrule

\multicolumn{10}{l}{\textbf{Completely Hierarchical Topology FHF (CH--FHF)}} \\
\midrule
\multirow{4}{*}{$H=1$}
& HierAvgPS & \underline{0.120} & 0.145 & 0.189 & \underline{0.124} & 0.151 & 0.193 & 0.022 & 0.018 \\
& $f$BU        & 0.123 & 0.146 & 0.189 & 0.127 & 0.151 & 0.193 & 0.000 & 0.000 \\
& $f$MinTs     & \textbf{0.120} & \textbf{0.145} & \textbf{0.186} & \textbf{0.124} & \textbf{0.150} & \textbf{0.190} & 0.000 & 0.000 \\
& $f$WLSv      & 0.121 & \underline{0.145} & \underline{0.188} & 0.125 & \underline{0.150} & \underline{0.192} & 0.000 & 0.000 \\
\cmidrule(l){1-10}

\multirow{4}{*}{$H=3$}
& HierAvgPS & \textbf{0.250} & 0.309 & 0.374 & \textbf{0.275} & 0.341 & 0.403 & 0.056 & 0.049 \\
& $f$BU        & 0.264 & 0.316 & 0.374 & 0.288 & 0.346 & 0.403 & 0.000 & 0.000 \\
& $f$MinTs     & \underline{0.250} & \textbf{0.303} & \textbf{0.367} & \underline{0.275} & \textbf{0.334} & \textbf{0.394} & 0.000 & 0.000 \\
& $f$WLSv      & 0.258 & \underline{0.309} & \underline{0.370} & 0.282 & \underline{0.340} & \underline{0.399} & 0.000 & 0.000 \\
\cmidrule(l){1-10}

\multirow{4}{*}{$H=6$}
& HierAvgPS & \underline{0.392} & \underline{0.486} & 0.574 & \underline{0.434} & \underline{0.539} & 0.627 & 0.084 & 0.081 \\
& $f$BU        & 0.421 & 0.505 & 0.574 & 0.460 & 0.555 & 0.627 & 0.000 & 0.000 \\
& $f$MinTs     & \textbf{0.392} & \textbf{0.471} & \textbf{0.559} & \textbf{0.433} & \textbf{0.524} & \textbf{0.610} & 0.000 & 0.000 \\
& $f$WLSv      & 0.410 & 0.490 & \underline{0.568} & 0.449 & 0.541 & \underline{0.620} & 0.000 & 0.000 \\
\bottomrule
\end{tabular*}
\end{threeparttable}
\end{table}

The $f$MinTs generally provides the strongest reconciled performance at levels 2 and 3, with larger improvements at the longer horizons. For example, at $H=6$, $f$MinTs reduces level-3 MASE from 0.575 (FedAvg) to 0.562 and RMSSE from 0.626 to 0.610, improvements of approximately 2.297\% and 2.615\%, respectively. At $H=1$, however, level-1 MASE for $f$MinTs is marginally higher than the unreconciled value. The $f$BU is coherent but is generally less accurate than $f$MinTs at upper levels. These results confirm coherence by FHF and indicate that coherence alone does not always guarantee an accuracy improvement. In terms of hierarchical aggregation variants, LN--FHF is generally less accurate than the other two topologies, especially at the top level. CH--FHF is more competitive. At $H=6$, CH--FHF--$f$MinTs attains MASE values of 0.392, 0.471, and 0.559 across levels 1--3 and RMSSE values of 0.433, 0.524, and 0.610, which also improves on FHF--$f$MinTs at all three levels of MASE and at levels 1--2 of RMSSE. Furthermore, all three reconciliation methods eliminate incoherence up to numerical precision. 

\begin{figure}[H]
    \centering
    \begin{subfigure}[t]{0.48\linewidth}
        \centering
        \includegraphics[width=\linewidth]{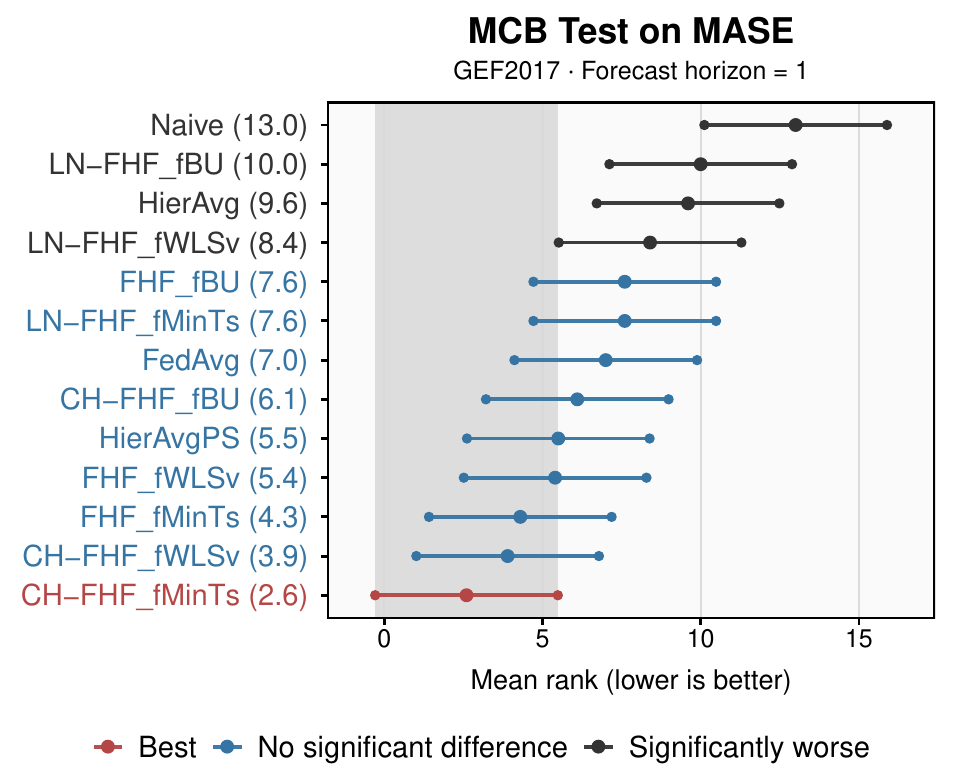}
    \end{subfigure}
    \hfill
    \begin{subfigure}[t]{0.48\linewidth}
        \centering
        \includegraphics[width=\linewidth]{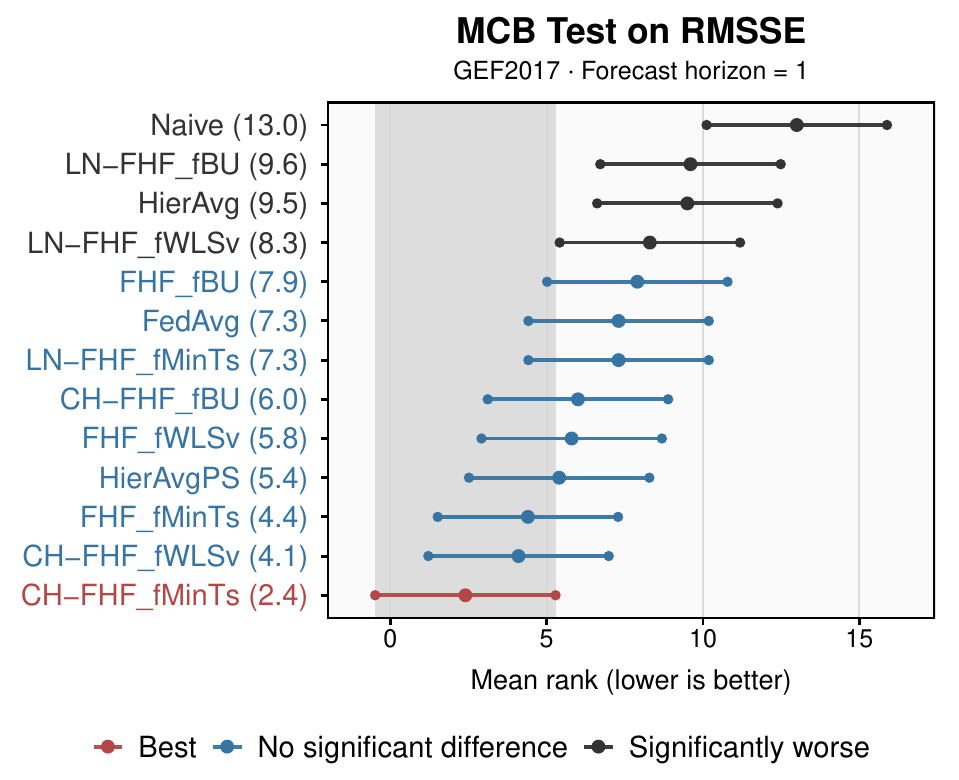}
    \end{subfigure}
    \caption{MCB test results on the GEF2017 hierarchy at horizon $H=1$.}
    \label{fig:mcb-gef2017-h1}
\end{figure}

\begin{figure}[H]
    \centering
    \begin{subfigure}[t]{0.48\linewidth}
        \centering
        \includegraphics[width=\linewidth]{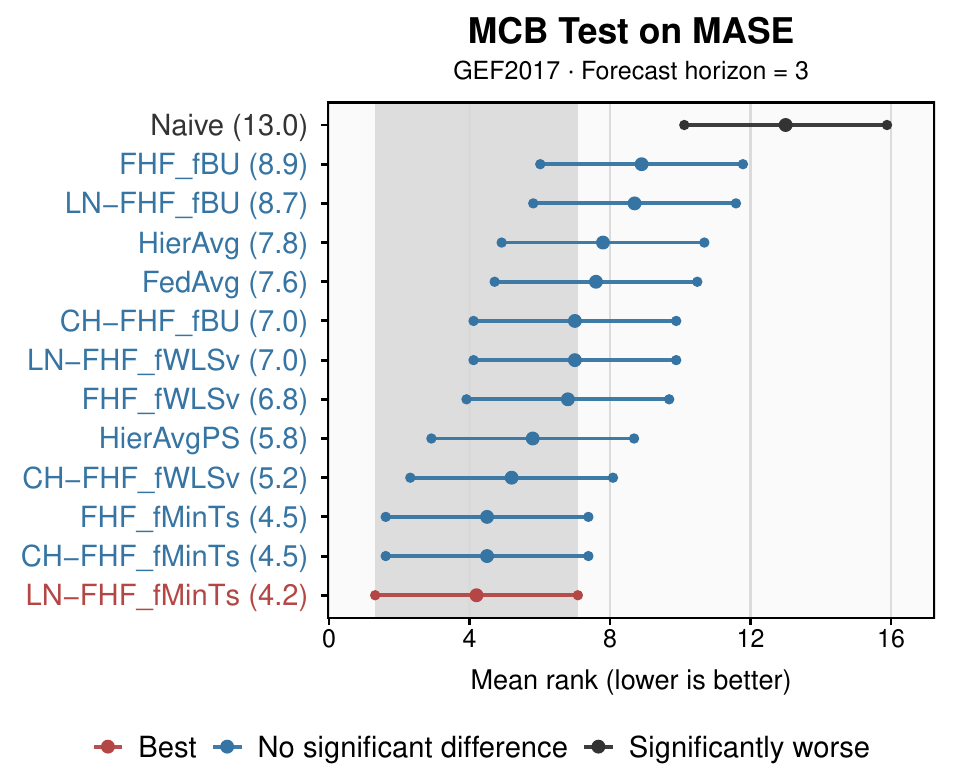}
    \end{subfigure}
    \hfill
    \begin{subfigure}[t]{0.48\linewidth}
        \centering
        \includegraphics[width=\linewidth]{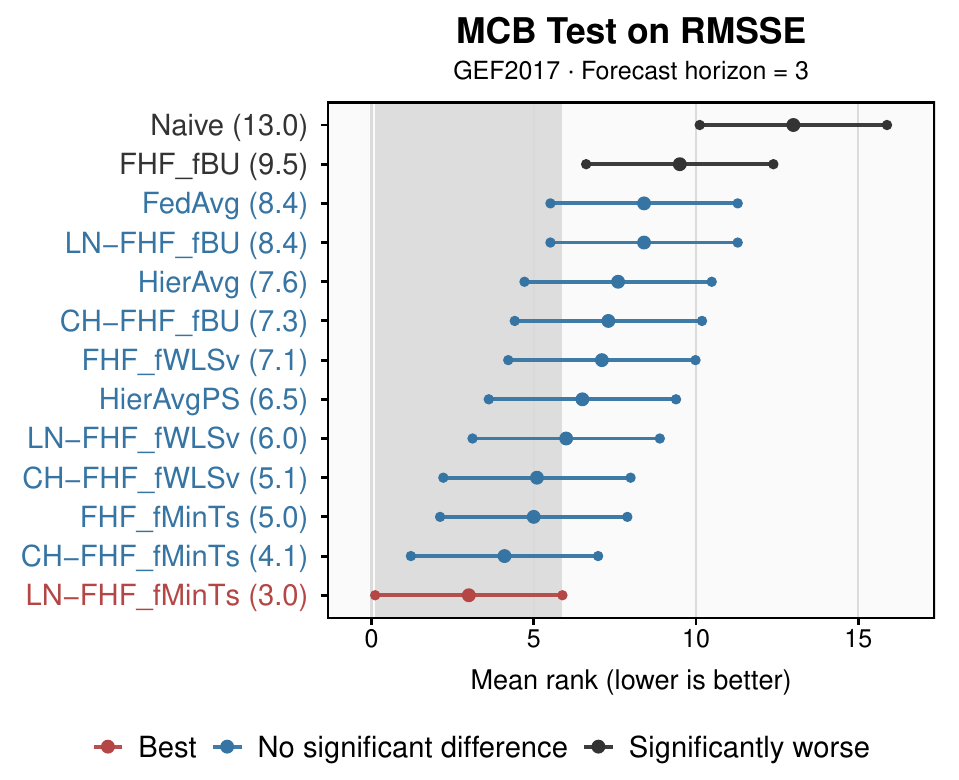}
    \end{subfigure}
    \caption{MCB test results on the GEF2017 hierarchy at horizon $H=3$.}
    \label{fig:mcb-gef2017-h3}
\end{figure}

\begin{figure}[H]
    \centering
    \begin{subfigure}[t]{0.48\linewidth}
        \centering
        \includegraphics[width=\linewidth]{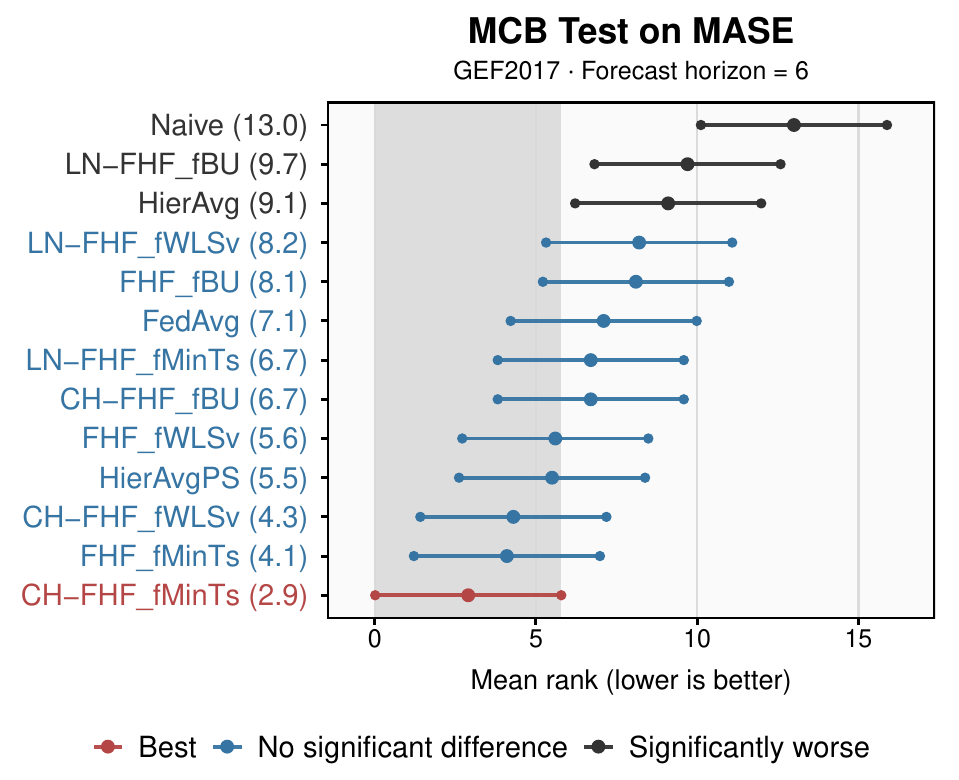}
    \end{subfigure}
    \hfill
    \begin{subfigure}[t]{0.48\linewidth}
        \centering
        \includegraphics[width=\linewidth]{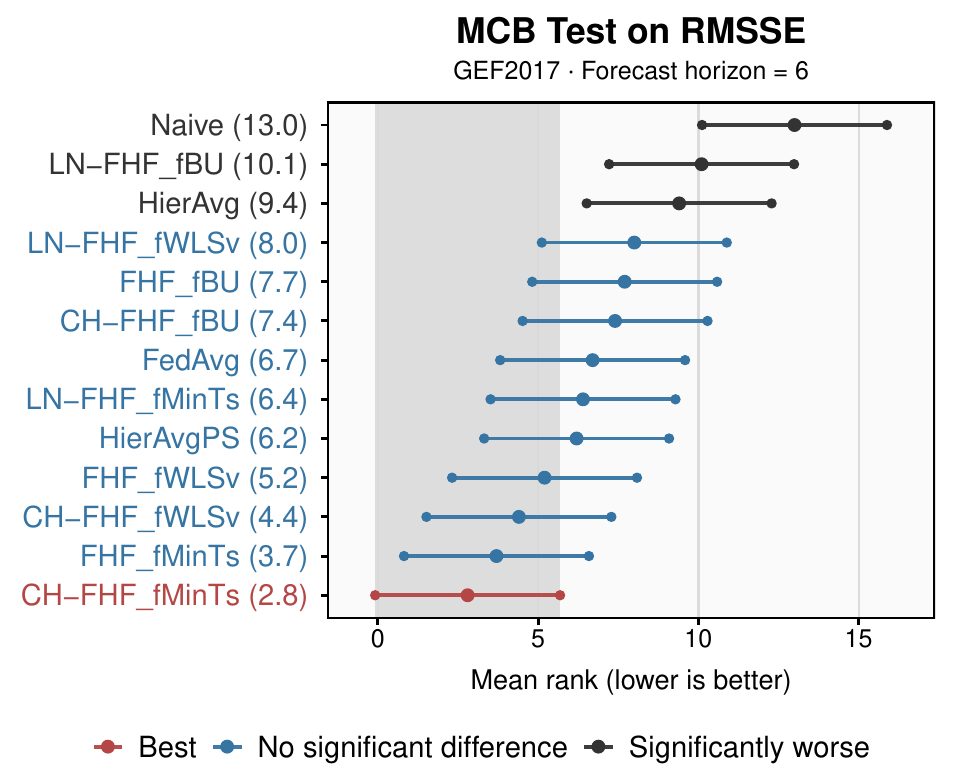}
    \end{subfigure}
    \caption{MCB test results on the GEF2017 hierarchy at horizon $H=6$.}
    \label{fig:mcb-gef2017-h6}
\end{figure}

Figures~\ref{fig:mcb-gef2017-h1}--\ref{fig:mcb-gef2017-h6} perform the MCB analysis separately for each horizon, using the ten series as the comparable tasks. At $H=1$, CH--FHF--$f$MinTs has the lowest mean rank for both MASE (2.6) and RMSSE (2.4), although several FHF and CH--FHF alternatives are not significantly different. At $H=3$, LN--FHF--$f$MinTs has the lowest mean rank for MASE (4.2) and RMSSE (3.0). The MASE comparison distinguishes only the naive benchmark from the best group, while the RMSSE comparison also identifies FHF--$f$BU as significantly worse. At $H=6$, CH--FHF--$f$MinTs again ranks first under MASE (2.9) and RMSSE (2.8). Because most confidence intervals overlap, no single best method can be identified. One possible reason is the small size of the GEF2017 hierarchy.

\begin{table}[H]
\centering
\begin{threeparttable}
\caption{\normalsize Forecast accuracy and mean absolute scaled incoherence (MASI) of hierarchical forecasting and reconciliation methods on the 360-series AusGrid2013 hierarchy. MASI reported as a multiple of the training naive scale. The \textbf{bold} and \underline{underlined} accuracy values indicate the best and second-best results within each method group and column.}
\label{tab:reconciled_ausgrid2013_results}
\scriptsize
\setlength{\tabcolsep}{1.8pt}
\renewcommand{\arraystretch}{1.04}

\begin{tabular*}{\textwidth}{@{\extracolsep{\fill}}lcccccccc@{}}
\toprule
\multicolumn{1}{c}{\textbf{AusGrid2013}} 
& \multicolumn{3}{c}{\textbf{MASE}} 
& \multicolumn{3}{c}{\textbf{RMSSE}} 
& \multicolumn{2}{c}{\textbf{MASI}} \\
\cmidrule(lr){1-1}\cmidrule(lr){2-4}\cmidrule(lr){5-7}\cmidrule(lr){8-9}
\textbf{Method ($H=1$)} 
& \textbf{L1} & \textbf{L2} & \textbf{L3} 
& \textbf{L1} & \textbf{L2} & \textbf{L3} 
& \textbf{L1} & \textbf{L2} \\
\midrule

Naive 
& 1.267 & 1.164 & 1.171 
& 1.199 & 1.140 & 1.134 
& 0.000 & 0.000 \\
\midrule

\multicolumn{9}{l}{\textbf{Federated Hierarchical Forecasting (FHF)}} \\
\midrule
FedAvg 
& \underline{1.067} & 1.094 & \textbf{1.133} 
& \underline{0.956} & 1.019 & 1.009 
& 0.399 & 0.175 \\
$f$BU 
& 1.171 & \textbf{1.082} & \textbf{1.133} 
& 1.165 & 1.022 & 1.009 
& 0.000 & 0.000 \\
$f$MinTs 
& \textbf{1.025} & 1.100 & 1.176 
& \textbf{0.914} & \textbf{1.005} & \textbf{1.006} 
& 0.000 & 0.000 \\
$f$WLSv 
& 1.119 & \underline{1.085} & \underline{1.142} 
& 1.082 & \underline{1.016} & \underline{1.008} 
& 0.000 & 0.000 \\
\midrule

\multicolumn{9}{l}{\textbf{Leaf--Node FHF with hierarchical topology     (LN--FHF)}} \\
\midrule
HierAvg 
& 1.250 & 1.114 & \textbf{1.149} 
& \underline{1.126} & 1.026 & 1.010 
& 0.373 & 0.189 \\
$f$BU 
& 1.227 & \underline{1.099} & \textbf{1.149} 
& 1.153 & 1.021 & 1.010 
& 0.000 & 0.000 \\
$f$MinTs 
& \textbf{1.117} & \textbf{1.096} & 1.164 
& \textbf{1.046} & \textbf{1.013} & \textbf{1.009} 
& 0.000 & 0.000 \\
$f$WLSv 
& \underline{1.216} & 1.102 & \underline{1.155} 
& 1.128 & \underline{1.019} & \underline{1.010} 
& 0.000 & 0.000 \\
\midrule

\multicolumn{9}{l}{\textbf{Completely Hierarchical Topology FHF (CH--FHF)}} \\
\midrule
HierAvgPS
& \underline{1.069} & 1.093 & \textbf{1.132} 
& \underline{0.960} & 1.019 & 1.010 
& 0.400 & 0.175 \\
$f$BU 
& 1.176 & \textbf{1.082} & \textbf{1.132} 
& 1.174 & 1.023 & 1.010 
& 0.000 & 0.000 \\
$f$MinTs 
& \textbf{1.025} & 1.100 & 1.176 
& \textbf{0.916} & \textbf{1.005} & \textbf{1.006} 
& 0.000 & 0.000 \\
$f$WLSv 
& 1.123 & \underline{1.084} & \underline{1.141} 
& 1.091 & \underline{1.016} & \underline{1.009} 
& 0.000 & 0.000 \\

\bottomrule
\end{tabular*}
\end{threeparttable}
\end{table}

Results of FHF, LN--FHF, and CH--FHF on the larger, 360-series AusGrid2013 hierarchy are reported in Table~\ref{tab:reconciled_ausgrid2013_results} at horizon $H=1$. The unreconciled FHF and CH--FHF forecasts are similar at all three levels, whereas LN--FHF has appreciably larger top-level errors. All reconciliation methods satisfy the aggregation constraints, reducing MASI from 0.373--0.400 (L1) and 0.175--0.189 (L2) to 0. The $f$MinTs provides the strongest top-level reconciled accuracy within every training group. CH--FHF--$f$MinTs has the lowest top-level MASE (1.025), while FHF--$f$MinTs has the lowest top-level RMSSE (0.914). Relative to unreconciled FHF (MASE 1.067 and RMSSE 0.956), FHF--$f$MinTs reduces these errors by approximately 3.990\% and 4.347\%, respectively. This advantage is not uniform across the hierarchy. At level 3, for example, CH--FHF--$f$MinTs increases MASE from 1.132 to 1.176, although it reduces RMSSE from 1.010 to 1.006. Reconciliation therefore redistributes error across levels and can improve aggregate forecasts while bottom-level MASE increases. $f$WLSv generally provides an intermediate compromise between $f$BU and $f$MinTs.

\begin{figure}[H]
    \centering
    \begin{subfigure}[t]{0.48\linewidth}
        \centering
        \includegraphics[width=\linewidth]{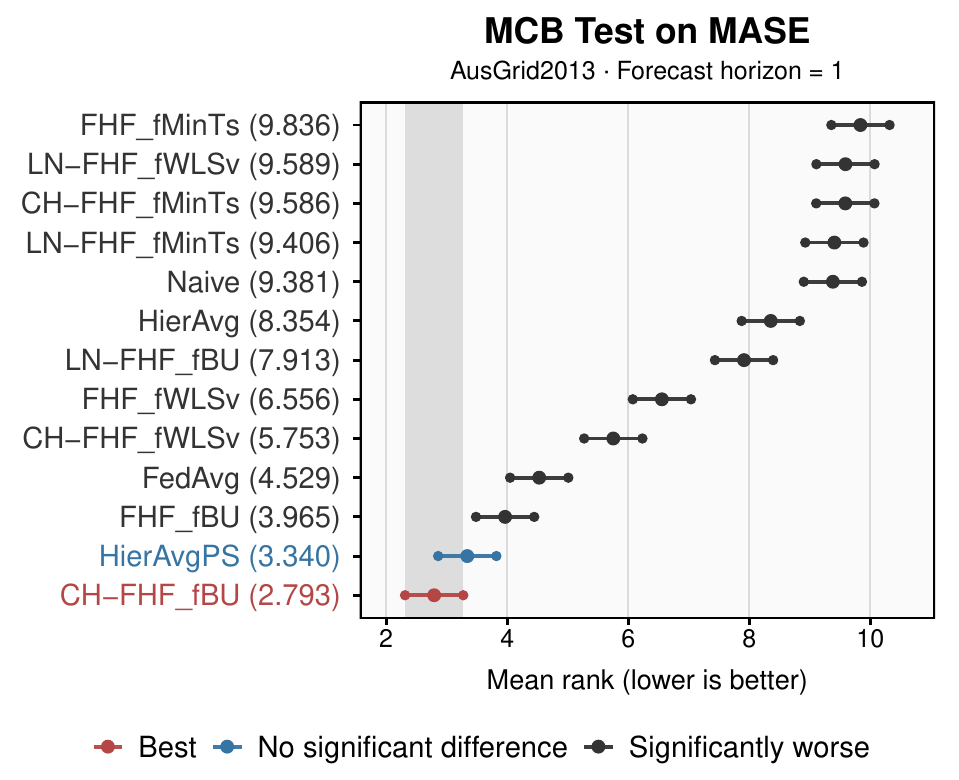}
    \end{subfigure}
    \hfill
    \begin{subfigure}[t]{0.48\linewidth}
        \centering
        \includegraphics[width=\linewidth]{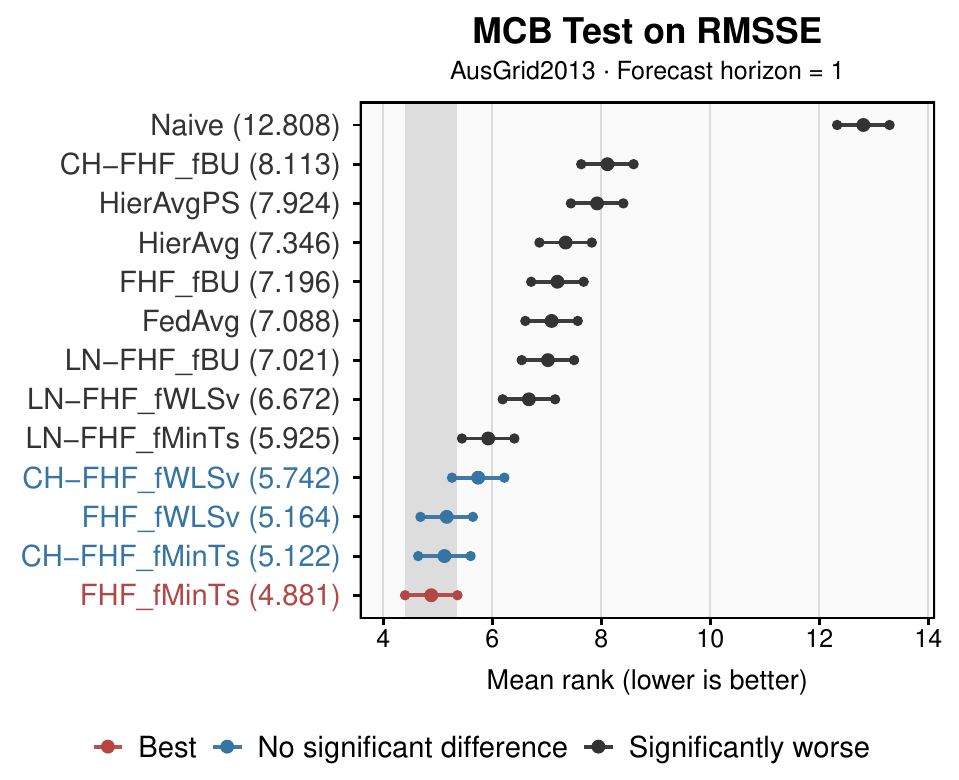}
    \end{subfigure}
    \caption{MCB test results for MASE and RMSSE on the AusGrid2013 hierarchy.}
    \label{fig:mcb-results}
\end{figure}

Figure~\ref{fig:mcb-results} presents the MCB results for the AusGrid2013 hierarchy and reveals a clear reversal between the two loss functions. For MASE, CH--FHF--$f$BU achieves the lowest mean rank (2.793), while unreconciled CH--FHF (HierAvgPS with mean rank 3.340) is not significantly different from it. For RMSSE, FHF--$f$MinTs has the lowest mean rank (4.881). CH--FHF--$f$MinTs (5.122), FHF--$f$WLSv (5.164), and CH--FHF--$f$WLSv (5.742) form the statistically indistinguishable best-performing group. These findings are consistent with Table~\ref{tab:reconciled_ausgrid2013_results}, in which $f$BU-based methods tend to perform favourably under MASE whereas $f$MinTs-based methods are preferred under RMSSE. Because RMSSE places greater weight on large forecast errors, this pattern is consistent with $f$MinTs reducing relatively large errors while redistributing, in some cases increasing, absolute errors across series and hierarchy levels. 

\subsection{Results for PPHF}
For private federated aggregation, Table~\ref{tab:dp-fedavg-main} compares the results of DP-FedAvg and FedAvg on the GEF2017 and AusGrid2013 datasets. On GEF2017, DP-FedAvg increases mean MASE from 0.178 to 0.479 and mean RMSSE from 0.182 to 0.472 relative to non-private FedAvg. The $f$MinTs gives the lowest non-private errors, with MASE of 0.176 and RMSSE of 0.180, while $f$OLS gives the lowest DP-FedAvg errors of 0.474 and 0.469, respectively. On AusGrid2013, the increase is smaller, with base MASE rising from 1.126 to 1.153 and RMSSE from 1.011 to 1.014. The $f$MinTs gives the lowest RMSSE under both training methods, with values of 1.006 and 1.010, respectively. All three reconciliation methods increase MASE relative to the corresponding AusGrid2013 base forecasts. Reconciliation therefore provides limited accuracy improvements after private training, with the effect varying by dataset and metric. 

\begin{table}[H]
\centering
\begin{threeparttable}
\caption{Mean metrics across series for FedAvg and DP-FedAvg. Base denotes unreconciled forecasts. \textbf{Bold} values indicate the lowest error within each dataset, method, and metric.} 
\label{tab:dp-fedavg-main}
\small
\renewcommand{\arraystretch}{1.12}
\begin{tabular*}{0.92\textwidth}{@{\extracolsep{\fill}}p{0.18\textwidth}*{4}{>{\centering\arraybackslash}p{\dimexpr0.185\textwidth-2\tabcolsep\relax}}@{}}
\toprule
\textbf{Method} & \multicolumn{2}{c}{\textbf{FedAvg}} & \multicolumn{2}{c}{\textbf{DP-FedAvg}} \\
\cmidrule(lr){2-3}\cmidrule(lr){4-5}
($r = 100,\text{ } H = 1$) & MASE & RMSSE & MASE & RMSSE \\
\midrule
\multicolumn{5}{@{}l}{\textbf{GEF2017} ($K=10$, $\sigma=0.3$, $s_{\mathrm{agg}}=0.03$, $\varepsilon=740.496$)} \\
\midrule
Base & 0.178 & 0.182 & 0.479 & 0.472 \\
$f$MinTs & \textbf{0.176} & \textbf{0.180} & 0.476 & 0.473 \\
$f$WLSv & 0.177 & 0.181 & 0.478 & 0.471 \\
$f$OLS & 0.177 & 0.180 & \textbf{0.474} & \textbf{0.469} \\
\midrule
\multicolumn{5}{@{}l}{\textbf{AusGrid2013} ($K=360$, $\sigma=1.2$, $s_{\mathrm{agg}}=0.003$, $\varepsilon=75.109$)} \\
\midrule
Base & \textbf{1.126} & 1.011 & \textbf{1.153} & 1.014 \\
$f$MinTs & 1.163 & \textbf{1.006} & 1.156 & \textbf{1.010} \\
$f$WLSv & 1.132 & 1.010 & 1.154 & 1.013 \\
$f$OLS & 1.166 & 1.010 & 1.165 & 1.014 \\
\bottomrule
\end{tabular*}
\begin{tablenotes}[flushleft]
\footnotesize
\item[] DP-FedAvg uses $C=1$ and $\delta=10^{-5}$. The reported $\varepsilon$ covers training, and $s_{\mathrm{agg}}=\sigma C/K$. FedAvg means use the unrounded series scores underlying Tables~\ref{tab:reconciled_gef_results} and~\ref{tab:reconciled_ausgrid2013_results}.
\end{tablenotes}
\end{threeparttable}
\end{table}

Furthermore, the privacy budgets are $\varepsilon=740.496$ for GEF2017 and $\varepsilon=75.109$ for AusGrid2013 at $\delta=10^{-5}$, providing weak formal privacy guarantees under full participation ($q=1$). Table~\ref{tab:dp-sampling-budgets}, calculated using the RDP formulas in Appendix~\ref{app:dp-fedavg-rdp-accounting}, illustrates the effect of subsampling rates under continuous RDP. However, for GEF2017 ($K=10$), even Poisson sampling with $q=0.1$, i.e.\ one client per round in expectation, yields a large budget of $\varepsilon=120.092$. Privacy budgets should therefore be interpreted alongside the client population, sampling rate, noise multiplier, and training duration, rather than compared in isolation.

\begin{table}[htbp]
    \centering
    \begin{threeparttable}
    \caption{Privacy budgets by sampling rate over 100 rounds at $\delta=10^{-5}$.}
    \label{tab:dp-sampling-budgets}
    \begin{tabular}{lccccc}
        \hline
        Sampling rate $q$ & 0.1 & 0.3 & 0.5 & 0.7 & 1.0 \\
        \midrule
        Total $\varepsilon^{(\text{GEF2017})}$ & \textbf{120.092} & 267.612 & 402.800 & 531.815 & 715.506 \\
        Total $\varepsilon^{(\text{AusGrid2013})}$ & \textbf{6.396} & 19.405 & 33.643 & 49.127 & 74.710 \\
        \hline
    \end{tabular}
    \begin{tablenotes}[flushleft]
        \footnotesize
        \item \textit{Note:} GEF2017 uses $\sigma=0.3$ and AusGrid2013 uses $\sigma=1.2$. 
    \end{tablenotes}
    \end{threeparttable}
\end{table}

\begin{figure}[htbp]
    \centering
    \includegraphics[width=\linewidth]{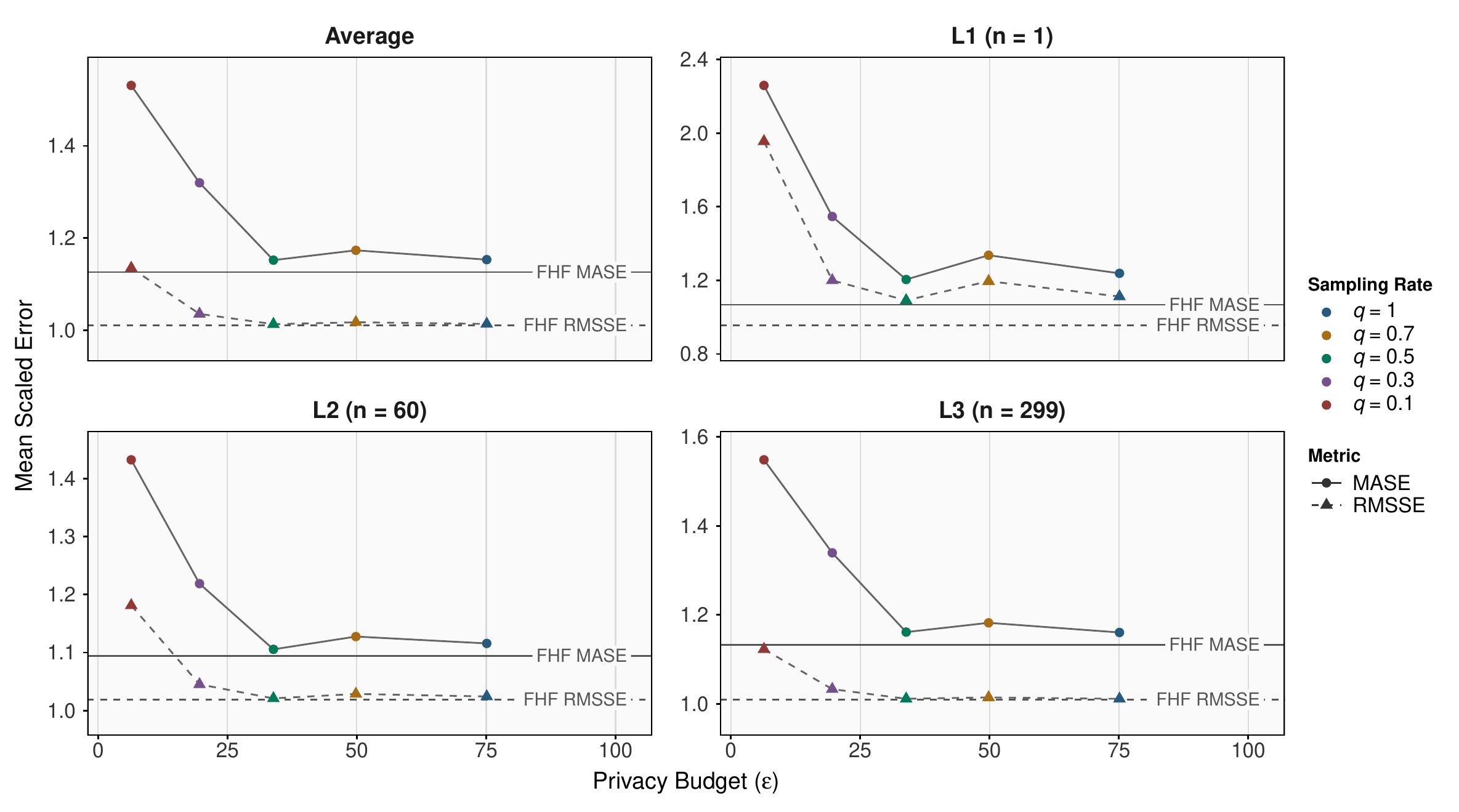}
    \caption{Privacy budgets and base forecast accuracy on AusGrid2013 after 100 rounds at $H=1$, $C=1.0$, $\sigma=1.2$, and $\delta=10^{-5}$. Grey dashed lines show the corresponding non-private errors.}
    \label{fig:dp-sampling-privacy-utility}
\end{figure}

Figure~\ref{fig:dp-sampling-privacy-utility} complements the hypothetical Poisson sampling calculations in Table~\ref{tab:dp-sampling-budgets} with saved AusGrid2013 PPHF training runs at $q\in\{0.1,0.3,0.5,0.7,1.0\}$. All five runs use 100 communication rounds, $H=1$, $C=1.0$, $\sigma=1.2$, and $\delta=10^{-5}$. The partial participation runs select exactly 36, 108, 180, or 252 of the 360 clients uniformly without replacement in each round for $q=0.1$, $0.3$, $0.5$, or $0.7$, respectively, and use the corresponding RDP accountant for fixed size sampling without replacement. Their recorded budgets are $\varepsilon=6.397$, $19.594$, $33.879$, and $49.816$, respectively, compared with $75.109$ for the historical full participation PPHF run. The four panels report unreconciled base forecast MASE and RMSSE averaged over all 360 nodes and separately over L1, L2, and L3, which contain 1, 60, and 299 series, respectively. Colours distinguish the sampling rates, while circles and solid lines denote MASE and triangles and dashed lines denote RMSSE. The grey horizontal lines labelled FHF MASE and FHF RMSSE provide the corresponding non-private full participation references.

At $q=0.5$, node mean MASE and RMSSE are 1.152 and 1.013, close to the legacy $q=1$ values of 1.153 and 1.014, while the recorded privacy budget is smaller. At $q=0.7$, however, node mean MASE and RMSSE are 1.173 and 1.017, slightly higher than at $q=0.5$ despite greater client participation. At $q=0.1$, these errors increase to 1.531 and 1.135. The deterioration is particularly pronounced at L1, where MASE rises from 1.205 at $q=0.5$ to 2.259 at $q=0.1$, and RMSSE rises from 1.091 to 1.955. Thus, the node average conceals a larger loss of accuracy at the system total. Under the partial participation implementation, reducing $q$ both reduces the expected number of updates contributed by each client over 100 rounds and increases the aggregate noise scale because fewer updates are averaged. These runs illustrate a trade-off between the recorded privacy budget and forecasting utility, although the observed relationship is not strictly monotonic. The deterioration at $q=0.7$ relative to $q=0.5$ may partly reflect randomness in client sampling, as different participating subsets alter the aggregated updates and the subsequent optimisation trajectory. However, the runs also use independent Gaussian noise, so the current results cannot isolate the contribution of sampling randomness. A deeper and more comprehensive investigation through repeated runs and controlled comparisons is therefore needed to characterise this mechanism and its interaction with DP noise.

\begin{table}[ht]
\centering
\begin{threeparttable}
\caption{Base and reconciled forecast accuracy for the 20-round DP-FedAvg sweeps at $H=1$. The reported $\varepsilon$ covers DP-FedAvg training, and $s_{\mathrm{agg}}=\sigma C/K$. Base denotes unreconciled forecasts and \textbf{bold} values indicate the lowest error in each accuracy column within each dataset panel, based on unrounded values.}
\label{tab:dp-fedavg-sweep}
\small
\setlength{\tabcolsep}{3pt}
\begin{tabular}{cccccccccccc}
\toprule
& & & & \multicolumn{4}{c}{Mean MASE} & \multicolumn{4}{c}{Mean RMSSE} \\
\cmidrule(lr){5-8}\cmidrule(lr){9-12}
$C$ & $\sigma$ & $\varepsilon$ & $s_{\mathrm{agg}}$ & Base & $f$MinTs & $f$WLSv & $f$OLS & Base & $f$MinTs & $f$WLSv & $f$OLS \\
\midrule
\multicolumn{12}{l}{\textbf{GEF2017} ($K=10$)} \\
\midrule
\multirow{4}{*}{0.2} & 0.3 & 184.941 & 0.006 & 3.201 & 3.202 & 3.201 & 3.201 & 2.998 & 2.999 & 2.998 & 2.999 \\
 & 0.6 & 63.962 & 0.012 & 3.225 & 3.224 & 3.225 & 3.224 & 3.030 & 3.028 & 3.030 & 3.029 \\
 & 0.9 & 36.204 & 0.018 & 3.271 & 3.268 & 3.271 & 3.270 & 3.078 & 3.074 & 3.078 & 3.077 \\
 & 1.2 & 25.402 & 0.024 & 3.318 & 3.313 & 3.318 & 3.316 & 3.122 & 3.115 & 3.122 & 3.120 \\
\cmidrule(l){1-12}
\multirow{4}{*}{0.5} & 0.3 & 184.941 & 0.015 & 1.673 & 1.572 & 1.673 & 1.667 & 1.575 & 1.449 & 1.575 & 1.568 \\
 & 0.6 & 63.962 & 0.030 & 2.041 & 1.916 & 2.041 & 2.031 & 1.907 & 1.764 & 1.907 & 1.895 \\
 & 0.9 & 36.204 & 0.045 & 2.059 & 2.018 & 2.059 & 2.052 & 1.900 & 1.833 & 1.900 & 1.889 \\
 & 1.2 & 25.402 & 0.060 & 2.720 & 2.689 & 2.719 & 2.760 & 2.514 & 2.487 & 2.512 & 2.554 \\
\cmidrule(l){1-12}
\multirow{4}{*}{1.0} & 0.3 & 184.941 & 0.030 & \textbf{0.450} & \textbf{0.448} & \textbf{0.450} & \textbf{0.448} & \textbf{0.436} & \textbf{0.436} & \textbf{0.435} & \textbf{0.436} \\
 & 0.6 & 63.962 & 0.060 & 1.279 & 1.266 & 1.279 & 1.290 & 1.178 & 1.167 & 1.177 & 1.187 \\
 & 0.9 & 36.204 & 0.090 & 3.032 & 3.012 & 3.025 & 3.131 & 3.111 & 3.071 & 3.099 & 3.277 \\
 & 1.2 & 25.402 & 0.120 & 5.555 & 5.473 & 5.474 & 6.364 & 5.086 & 4.997 & 5.002 & 5.893 \\
\midrule
\multicolumn{12}{l}{\textbf{AusGrid2013} ($K=360$)} \\
\midrule
\multirow{4}{*}{0.2} & 0.3 & 184.941 & 0.00017 & 1.803 & 1.904 & 1.807 & 1.830 & 1.434 & 1.441 & 1.435 & 1.431 \\
 & 0.6 & 63.962 & 0.00033 & 1.802 & 1.904 & 1.806 & 1.830 & 1.434 & 1.442 & 1.435 & 1.431 \\
 & 0.9 & 36.204 & 0.00050 & 1.802 & 1.904 & 1.805 & 1.830 & 1.435 & 1.442 & 1.435 & 1.431 \\
 & 1.2 & 25.402 & 0.00067 & 1.801 & 1.905 & 1.805 & 1.830 & 1.435 & 1.443 & 1.435 & 1.431 \\
\cmidrule(l){1-12}
\multirow{4}{*}{0.5} & 0.3 & 184.941 & 0.00042 & 1.251 & 1.283 & 1.253 & 1.257 & 1.089 & 1.077 & 1.089 & 1.086 \\
 & 0.6 & 63.962 & 0.00083 & 1.251 & 1.282 & 1.252 & 1.256 & 1.089 & 1.077 & 1.089 & 1.086 \\
 & 0.9 & 36.204 & 0.00125 & 1.250 & 1.281 & 1.252 & 1.255 & 1.089 & 1.077 & 1.089 & 1.086 \\
 & 1.2 & 25.402 & 0.00167 & 1.250 & 1.279 & 1.251 & 1.255 & 1.089 & 1.077 & 1.088 & 1.085 \\
\cmidrule(l){1-12}
\multirow{4}{*}{1.0} & 0.3 & 184.941 & 0.00083 & \textbf{1.199} & 1.187 & \textbf{1.198} & \textbf{1.195} & 1.066 & \textbf{1.058} & 1.066 & 1.065 \\
 & 0.6 & 63.962 & 0.00167 & 1.201 & 1.184 & 1.200 & 1.195 & 1.066 & 1.058 & 1.066 & 1.065 \\
 & 0.9 & 36.204 & 0.00250 & 1.204 & 1.182 & 1.203 & 1.196 & \textbf{1.066} & 1.058 & 1.066 & 1.065 \\
 & 1.2 & 25.402 & 0.00333 & 1.208 & \textbf{1.180} & 1.206 & 1.197 & 1.066 & 1.058 & \textbf{1.066} & \textbf{1.065} \\
\bottomrule
\end{tabular}
\end{threeparttable}
\end{table}

To examine the effects of clipping and noise on forecast accuracy, Table~\ref{tab:dp-fedavg-sweep} compares base and reconciled forecasts after 20 training rounds, using $C\in\{0.2,0.5,1.0\}$ and $\sigma\in\{0.3,0.6,0.9,1.2\}$. All configurations use $H=1$, full participation, and $\delta=10^{-5}$. Each reported $\varepsilon$ bounds the cumulative privacy loss for one node client across all 20 rounds of one run. At fixed $\sigma$, the sensitivity $C/K$ and noise standard deviation $\sigma C/K$ have a fixed ratio, giving the same privacy budget across clipping bounds and client populations.

The clipping bound and noise multiplier affect forecasting accuracy through different mechanisms. At $\sigma=0.3$, reducing $C$ from 1.0 to 0.2 increases base MASE from 0.450 to 3.201 on GEF2017 and from 1.199 to 1.803 on AusGrid2013, while $\varepsilon$ remains 184.941. A smaller $C$ restricts the magnitude of client updates and can suppress the information available for learning. At $C=0.2$, base MASE remains above 3.2 on GEF2017 and 1.8 on AusGrid2013 across all tested noise multipliers. Adjusting $\sigma$ therefore provides little recovery from the poor accuracy in this clipping regime. At $C=1.0$, increasing $\sigma$ from 0.3 to 1.2 reduces $\varepsilon$ from 184.941 to 25.402, but raises GEF2017 base MASE from 0.450 to 5.555, more than twelve times its initial value. The corresponding AusGrid2013 change is much smaller, from 1.199 to 1.208. Thus, excessive clipping and large noise multipliers can each severely restrict forecast utility. Under the same training settings, equal $C$ and $\sigma$ give equal privacy budgets, but the aggregate noise standard deviation is $s_{\mathrm{agg}}=\sigma C/K$, which is therefore $1/36$ as large on AusGrid2013 ($K=360$) as on GEF2017 ($K=10$). The client population directly changes the perturbation applied during training, so the same privacy loss can correspond to substantially different forecasting utility. 

The reconciliation methods differ in how they use residual information. The $f$OLS uses $\mathbf W_h=\mathbf I_n$, so its operator depends only on the hierarchy. The $f$WLSv uses residual variances to weight forecast adjustments and ignores covariances between series. The $f$MinTs retains these covariances and shrinks the estimated covariance matrix towards a scaled identity matrix to stabilise estimation. The latter two operators therefore change with the training residuals. At $C=1.0$ and $\sigma=1.2$ on GEF2017, $f$MinTs and $f$WLSv reduce MASE from 5.555 to 5.473 and 5.474, respectively, both improvements of about 1.5\%, whereas $f$OLS increases it to 6.364, a deterioration of 14.6\%. On AusGrid2013, the corresponding MASE reductions are 2.3\%, 0.2\%, and 0.9\%. These differences suggest that using residual information can help the reconciliation adapt to the errors left by private training. The benefit depends on the configuration. At $C=0.2$ and $\sigma=0.3$, $f$MinTs increases AusGrid2013 MASE from 1.803 to 1.904, or 5.6\%. All three methods satisfy the hierarchy constraints, while their accuracy depends on the base forecasts and the covariance specification.

The other two DP mechanisms protect information exchanged during reconciliation. Clients perturb residuals before sending them to the coordinator, and perturb each base forecast once before forming the contributions sent to other owners. Both mechanisms can interfere with the information used for forecasting. For the residual estimator used here, clipping changes residual dependence, while independent noise inflates diagonal variances and introduces estimation error in the off-diagonal terms. Because the estimator retains the added noise covariance, dominant noise can move reconciliation towards OLS under equal noise variances or towards weighting based on noise variances under unequal variances, with shrinkage also affecting $f$MinTs (Appendix~\ref{app:noise-dominated-limits}). The small accuracy changes observed here can therefore occur even when the original covariance information is poorly preserved, since $f$OLS already performs similarly to the covariance estimators on these hierarchies. Direct forecast perturbation causes much larger accuracy losses. At $\varepsilon_y=20$, GEF2017 $f$WLSv MASE rises from 0.177 to 0.740 (Appendix~\ref{app:private-base-forecast-cwdr-illustration}). For independent forecast perturbations $\eta_{i,t,h}$, the noise variance at recipient $j$ is $\sum_i P_h^{(m)}[j,i]^2\operatorname{Var}(\eta_{i,t,h})$. Zero mean therefore does not guarantee cancellation in the reconciled forecasts. Reconciliation preserves coherence while this noise continues to affect accuracy. The broader difficulty of preserving forecast accuracy at acceptable privacy levels is also reported by \citet{bale2026protect} for protected time series. The three privacy mechanisms protect different units and are evaluated separately. PPHF may retain useful forecasting accuracy if a suitable balance can be found between the allowed privacy loss and the distortions introduced at each stage.

\section{Conclusion and Future Work}\label{sec:conclusion}
We developed Federated Hierarchical Forecasting (FHF) for distributed hierarchical time series. FHF learns a shared forecasting model from local observations and reconciles the resulting forecasts by exchanging weighted contributions computed by the owners. Proposition 1 shows that, when all contributions are delivered exactly once, this procedure gives the same coherent forecasts as applying the same linear reconciliation matrix centrally to the same base forecasts. Compared with base forecasts on GEF2017 and AusGrid2013 datasets, FHF eliminated incoherence and could improve accuracy at some aggregated levels. Note that the improvement in accuracy varies across levels, horizons, and metrics. We further evaluated flat FHF and two hierarchical variants. LN–FHF trains on leaf series and aggregates models through parent nodes, while CH–FHF also uses parent series for training. These hierarchical variants can be more flexible since aggregators at upper levels can adapt more local aggregation iterations.

Furthermore, Privacy-Preserving Hierarchical Forecasting (PPHF) extends FHF with three differential privacy mechanisms. Under the stated assumptions, DP-FedAvg provides client-level protection for local updates and the global models, while the local DP mechanisms protect individual residual and base forecast releases. Based on the RDP accounting, the privacy budget cannot be a direct metric for privacy protection, as the lowest sampling rate can still result in a large privacy loss. In the DP-FedAvg sensitivity analysis, identical training privacy budgets corresponded to different forecast errors as clipping and aggregate noise varied. The supplementary experiments showed that direct base forecast perturbation could substantially reduce accuracy, which presents the same results as other recent research, such as \citep{bale2026protect}.

So far, the proposed FHF and PPHF have only been verified on two energy datasets and one LSTM model. Tests on other datasets and forecast models, such as the M5 retail dataset and the Transformer-based forecasting models, need more exploration. Additionally, asynchronous and heterogeneous systems or devices may also need to be considered in future work. Future work should investigate how client sampling and noise calibration can improve the trade-off between training privacy and forecast accuracy, possibly develop end-to-end privacy accounting under a common adjacency relation across forecasting and reconciliation phases, and measure the communication costs of decentralised reconciliation on real networks.

\section*{Code}
\label{sec:code}

The \texttt{Pyhon} and \texttt{R} code used in this study is available  \href{https://github.com/y1ngjiezhao/Privacy-Preserving-Hierarchical-Forecasting}{here}.



\section*{Funding}
Yingjie Zhao is supported by \href{https://doi.org/10.82133/C42F-K220}{Research Training Program (International) Scholarship} from the Australian Government. Dr. Mahdi Abolghasemi and Prof. Raja Jurdak acknowledge the IIF-SAS funding for the methodology section in 2025.

\newpage
\appendix
\section{DP-FedAvg Settings and RDP Accounting}
\label{app:dp-fedavg-rdp-accounting}
\label{app:dp-experimental-settings}

The DP-FedAvg base forecasts in the main experiments and sensitivity analysis in Section~\ref{sec:results} are reconciled using $f$MinTs, $f$WLSv, and $f$OLS. For each run, $f$MinTs estimates the covariance matrix from the training residuals using the Ledoit and Wolf estimator, while $f$WLSv uses the sample residual variances and $f$OLS uses an identity matrix.

\subsection{\revision{Sampled Gaussian mechanism}}

The original DP-FedAvg algorithm samples clients, clips their model updates, and adds Gaussian noise to the aggregate. A moments accountant tracks the user-level privacy loss over the training rounds \citep{mcmahan2018dprlm}. To express this calculation in RDP \citep{mironov2019sampled}, let $q$ denote the probability that a client participates in a round, $\sigma$ the noise standard deviation divided by the sensitivity bound, and $\nu>1$ the RDP order. After normalising the sensitivity to one, let $\phi_0$ and $\phi_1$ be the densities of $\mathcal N(0,\sigma^2)$ and $\mathcal N(1,\sigma^2)$, respectively, and let $\phi_q=(1-q)\phi_0+q\phi_1$. When clients are sampled independently, the RDP bound for one round is
\begin{align}
\label{eq:dp-fedavg-sampled-rdp}
\rho_\nu(q,\sigma) =\frac{1}{\nu-1}\log\max\{A_\nu,B_\nu\},\quad
A_\nu =\int_{\mathbb R}\phi_0(x)
\left(\frac{\phi_q(x)}{\phi_0(x)}\right)^\nu\,dx,
\quad
B_\nu
=\int_{\mathbb R}\phi_q(x)
\left(\frac{\phi_0(x)}{\phi_q(x)}\right)^\nu\,dx.
\nonumber
\end{align}
For integer $\nu\geq2$, expanding $A_\nu$ gives
\begin{equation}
A_\nu
=\sum_{j=0}^{\nu}\binom{\nu}{j}
(1-q)^{\nu-j}q^j
\exp\!\left(\frac{j(j-1)}{2\sigma^2}\right).
\label{eq:dp-fedavg-sampled-moment}
\end{equation}

Under Poisson subsampling, each of the $K$ clients is selected independently with probability $q$ in each round. The number of participating clients $N_r$ therefore follows $\operatorname{Binomial}(K,q)$, with $\mathbb E[N_r]=Kq$. For example, $K=10$ and $q=0.1$ give one participating client per round in expectation, although a round may contain zero, one, or several clients. Selecting exactly one client per round is fixed-size sampling without replacement, which requires a different privacy accountant.

Table~\ref{tab:dp-sampling-budgets} calculates privacy budgets under Poisson subsampling. Its entries with $q<1$, including $q=0.1$, describe hypothetical sampling settings. The models in Tables~\ref{tab:dp-fedavg-main} and~\ref{tab:dp-fedavg-sweep} were trained with full participation ($q=1$), so their budgets are calculated without sampling amplification. The partial participation experiments in Figure~\ref{fig:dp-sampling-privacy-utility} use fixed-size sampling without replacement, with the corresponding accounting described in Appendix~\ref{app:dp-fedavg-sampling-settings}.

\subsection{\revision{Full-participation accounting}}
All clients participate in every round of the experiments in Tables~\ref{tab:dp-fedavg-main} and~\ref{tab:dp-fedavg-sweep}, giving $q=1$. Consequently, $\phi_q=\phi_1$ and there is no sampling amplification. Evaluating the two integrals gives the same Gaussian divergence in both directions, $A_\nu=B_\nu=\exp\{\nu(\nu-1)/(2\sigma^2)\}$. For integer orders, retaining only the $j=\nu$ term in Equation~\eqref{eq:dp-fedavg-sampled-moment} gives the same result. Thus, for every real $\nu>1$,
\begin{equation}
\rho_\nu(1,\sigma)=\frac{\nu}{2\sigma^2}.
\label{eq:dp-fedavg-full-participation-rdp}
\end{equation}
Under the fixed-slot zero-out adjacency defined in Section~\ref{sec:dp-fedavg}, the conditional sensitivity in each round is bounded by $Ca$ and the Gaussian standard deviation is $\sigma Ca$. Substituting these quantities into the Gaussian RDP formula gives
$\nu(Ca)^2/[2(\sigma Ca)^2]=\nu/(2\sigma^2)$ \citep{mironov2017rdp}.

Composing the privacy losses over $R$ rounds, allowing each round to depend on the previous released models, gives
$\rho_\nu^{(R)}\leq R\nu/(2\sigma^2)$.
At a specified $\delta$, the corresponding $(\varepsilon,\delta)$ guarantee is obtained from
$\varepsilon=\rho_\nu^{(R)}+\log(1/\delta)/(\nu-1)$ \citep{mironov2017rdp}. The numerical accountant therefore calculates the budget for each full participation run as
\begin{equation}
\boxed{\displaystyle
\varepsilon_\Lambda(\delta)=\min_{\nu\in\Lambda}\left\{
\frac{R\nu}{2\sigma^2}+\frac{\log(1/\delta)}{\nu-1}
\right\}.}
\label{eq:dp-fedavg-rdp-composition}
\end{equation}
The numerical accountant uses
$\Lambda=\{1.25,1.5,1.75\}\cup\{2,3,\ldots,64\}\cup\{96,128,192,256,384,512\}$.
The reported budgets are obtained by minimising over this finite set of orders. For $R=100$, $\delta=10^{-5}$, and $\sigma=0.3$ or $1.2$, the selected orders are $1.25$ and $1.5$, respectively, giving $\varepsilon_\Lambda=740.496$ and $75.109$. For $R=20$, the noise multipliers $0.3,0.6,0.9,1.2$ give the bounds $184.941,63.962,36.204,25.402$, respectively. Each budget applies to one run. If models from several runs on the same protected inputs are released, their combined privacy loss must also be accounted for.

Minimising over all real orders $\nu>1$ gives
$R/(2\sigma^2)+2\sqrt{R\log(1/\delta)/(2\sigma^2)}$.
This minimum can be smaller than the budget obtained from the finite grid used in the tables. Under replacement adjacency, the sensitivity doubles, so the same Gaussian noise corresponds to a noise multiplier of $\sigma/2$.

\subsection{Partial participation comparison}
\label{app:dp-fedavg-sampling-settings}

The AusGrid2013 experiments in Figure~\ref{fig:dp-sampling-privacy-utility} use $K=360$, $R=100$, $H=1$, $C=1.0$, $\sigma=1.2$, and $\delta=10^{-5}$. For $q=0.1$ and $q=0.5$, exactly $m=qK=36$ or 180 clients are sampled uniformly without replacement in each round. Their clipped updates are averaged with weight $1/m$. A client can be selected at most once within a round and may be selected again in later rounds. Gaussian noise is calibrated with a sensitivity multiplier of two, giving $s_{\mathrm{agg}}=2\sigma C/m$, or approximately 0.067 and 0.013, respectively.

The recorded budgets are $\varepsilon=6.397$ and $33.879$, calculated under client-level add/remove adjacency using fixed-size without-replacement Gaussian RDP composition. Under this adjacency, two inputs differ by the addition or removal of one client's training data. The calculation uses public population-size calibration and fixed public sample sizes. It assumes that subsets are drawn independently in each round, the sampling and Gaussian randomness are fresh and hidden, and the aggregation server is trusted to add the noise. These budgets cover the released global models.

\section{Private Residual-Covariance Estimation}
\label{app:multiscale-residual-covariance}
\label{sec:dp-residual-covariance}

For private covariance estimation, client $i$ clips each training residual on its original scale to $[-B_{i,h},B_{i,h}]$. Independent Laplace noise is then added before the residual is sent to the coordinator,
\begin{equation}
\widetilde e_{i,t,h}=\operatorname{clip}(e_{i,t,h};-B_{i,h},B_{i,h})+\xi_{i,t,h},
\qquad \xi_{i,t,h}\sim\operatorname{Laplace}(0,b_{i,h}),
\qquad b_{i,h}=2B_{i,h}/\varepsilon_e.
\label{eq:dp-residual-release}
\end{equation}
With the fitted model and clipping bounds fixed, replacing one residual coordinate has sensitivity $2B_{i,h}$. The release therefore satisfies event-level $\varepsilon_e$-LDP. The bounds must be the same for adjacent inputs, and estimating them from protected data requires separate privacy accounting. This guarantee applies to a single residual event and does not cover the complete residual history or the observations used to fit the model.

Let $\widetilde{\mathbf E}_h$ and $\overline{\mathbf E}_h$ contain the private and clipped residuals, respectively, with $T_e$ rows. Using the centring matrix $\mathbf H=\mathbf I_{T_e}-\mathbf1\mathbf1^\top/T_e$, the coordinator computes
\begin{equation}
\mathbf A_h=\frac{\widetilde{\mathbf E}_h^\top\mathbf H\widetilde{\mathbf E}_h}{T_e-1},
\qquad
\mathbb E[\mathbf A_h\mid\overline{\mathbf E}_h]
=\widehat{\mathbf W}^{\mathrm{clip}}_h+2\operatorname{diag}(b_{1,h}^2,\ldots,b_{n,h}^2),
\label{eq:dp-covariance-expectation}
\end{equation}
where $\widehat{\mathbf W}^{\mathrm{clip}}_h$ is the sample covariance of the clipped residuals. For WLSv, the covariance matrix is $\operatorname{Diag}(\Pi_\rho(\mathbf A_h))$. Here $\Pi_\rho$ replaces each eigenvalue below $\rho=10^{-6}$ by $\rho$, keeping the eigenvectors unchanged, and $\operatorname{Diag}$ retains the diagonal entries to form a diagonal matrix. This adjustment ensures that the covariance matrix is positive definite. MinTs uses the Ledoit and Wolf covariance estimate with a scaled identity target and applies the same lower bound to its eigenvalues \citep{p1_lr_MinTs_LLestimator_ledoit2004wellconditioned}. Both methods retain the noise variance added in Equation~\eqref{eq:dp-covariance-expectation}. Since the coordinator uses the private residuals, covariance estimation and construction of the reconciliation matrix are post-processing of those releases.

\subsection{Experimental settings and results}

\begin{table}[H]
\centering
\begin{threeparttable}
\caption{Mean forecast errors under fixed and quantile residual clipping, with non-private FHF base forecasts.}
\label{tab:dp-covariance-results}
\small
\begin{tabular}{@{}lrrrr@{}}
\toprule
 & \multicolumn{2}{c}{$f$MinTs} & \multicolumn{2}{c}{$f$WLSv}\\
\cmidrule(lr){2-3}\cmidrule(lr){4-5}
Clipping / retention & MASE & RMSSE & MASE & RMSSE\\
\midrule
\multicolumn{5}{@{}l}{\textbf{GEF2017}}\\
\midrule
Non-DP & 0.176 & 0.180 & 0.177 & 0.181\\
\rowcolor[gray]{0.92}
$f$OLS& 0.177 & 0.180 & 0.177 & 0.180\\
Fixed bound & 0.177 & 0.180 & 0.177 & 0.180\\
99.5\% & 0.177 & 0.181 & 0.177 & 0.181\\
75\% & 0.177 & 0.181 & 0.177 & 0.181\\
50\% & 0.177 & 0.181 & 0.177 & 0.181\\
25\% & 0.177 & 0.181 & 0.177 & 0.181\\
0.5\% & 0.177 & 0.181 & 0.177 & 0.181\\
\midrule
\multicolumn{5}{@{}l}{\textbf{AusGrid2013}}\\
\midrule
Non-DP & 1.163 & 1.006 & 1.132 & 1.010\\
\rowcolor[gray]{0.92}
$f$OLS& 1.166 & 1.010 & 1.166 & 1.010\\
Fixed bound& 1.166 & 1.009 & 1.166 & 1.010\\
99.5\% & 1.135 & 1.010 & 1.135 & 1.010\\
75\% & 1.128 & 1.010 & 1.128 & 1.010\\
50\% & 1.127 & 1.011 & 1.127 & 1.011\\
25\% & 1.126 & 1.011 & 1.127 & 1.011\\
0.5\% & 1.127 & 1.011 & 1.128 & 1.010\\
\bottomrule
\end{tabular}
\end{threeparttable}
\end{table}

The one-step experiments use non-private FHF base forecasts, which are held fixed while the residual clipping settings are varied. Each client has 99,288 training residuals for GEF2017 and 13,968 for AusGrid2013, and all settings use $\varepsilon_e=1$. With the fixed bound $B_{i,h}=0.0005$, the Laplace scale is 0.001. For quantile clipping, the bound is calculated as
\begin{equation}
B_{i,h}(\gamma)=Q_\gamma\bigl(\{|e_{i,t,h}|:t\in\mathcal T_{\mathrm{train}}\}\bigr),
\qquad \gamma\in\{0.995,0.75,0.50,0.25,0.005\}.
\label{eq:app-multiscale-residual-quantile-bounds}
\end{equation}
Here retention denotes the target percentage of residuals left unclipped. All residuals remain in the sample, including those whose values are clipped. The quantiles are estimated without privacy protection, so the LDP guarantee is conditional on the resulting bounds and excludes their calibration. Table~\ref{tab:dp-covariance-results} reports arithmetic mean errors across nodes, with error scales calculated from the training data and one noise seed used for each configuration.

The fixed bound clips 99.996\% of the GEF2017 residuals and 99.502\% of the AusGrid2013 residuals. The resulting forecast errors are close to those of $f$OLS. Under quantile clipping, both methods give a MASE of 0.177 and an RMSSE of 0.181 on GEF2017 at every retention level. On AusGrid2013, reducing retention from 99.5\% to 25\% lowers $f$MinTs MASE from 1.135 to 1.126 and $f$WLSv MASE from 1.135 to 1.127, while RMSSE changes from 1.010 to 1.011. Reducing retention further to 0.5\% gives no additional MASE improvement. Since $f$OLS already performs similarly to the non-private covariance methods, these small differences in forecast accuracy alone do not show that residual dependence is preserved.

\subsection{Noise-dominated limits}
\label{app:noise-dominated-limits}

To examine how the added noise affects reconciliation, let $\mathbf P(\mathbf W)=\mathbf S(\mathbf S^\top\mathbf W^{-1}\mathbf S)^{-1}\mathbf S^\top\mathbf W^{-1}$, where $\mathbf S$ has full column rank. Suppose that the signal covariance is finite, with $\Sigma\succeq0$, and the diagonal noise covariance is $t^2\mathbf D_0$, with $\mathbf D_0\succ0$. Multiplying $\mathbf W$ by a positive scalar leaves $\mathbf P(\mathbf W)$ unchanged. By continuity,
\begin{equation}
\lim_{t\to\infty}\mathbf P(\Sigma+t^2\mathbf D_0)
=\lim_{t\to\infty}\mathbf P(\Sigma/t^2+\mathbf D_0)
=\mathbf P(\mathbf D_0).
\label{eq:app-multiscale-dp-reconciliation-ols-limit}
\end{equation}
As the noise variance increases, the reconciliation matrix therefore approaches OLS when the noise variances are equal, and WLS weighted by the noise variances when they differ. For the MinTs estimator with a scaled identity target, if the shrinkage coefficient converges to $\lambda_*$, the limiting reconciliation matrix is $\mathbf P(\mathbf D_{\lambda_*})$, where $\mathbf D_{\lambda_*}=(1-\lambda_*)\mathbf D_0+\lambda_*\operatorname{tr}(\mathbf D_0)\mathbf I_n/n$. This gives OLS under full shrinkage or equal noise variances. These limits describe population covariances that retain the added noise variance, and also apply to consistent estimates as the sample size increases. Subtracting the noise covariance changes the limit. With a fixed sample and one noise seed, the experimental results need not reach these limits.

\Needspace{8\baselineskip}
\section{Private Distributed Reconciliation}
\label{app:private-base-forecast-cwdr-illustration}
\label{sec:private-base-forecast-contributions}

Client $i$ clips each base forecast using the first and ninety-ninth percentiles of training targets in slot $s=s(t+h)$. With lower bound $L_{i,s}\geq0$ and upper bound $U_{i,s}$, the client releases
\begin{equation}
\hat y^{\mathrm{DP}}_{i,t+h|t}=\bar y_{i,t+h|t}+\eta_{i,t,h},
\quad \bar y_{i,t+h|t}=\operatorname{clip}(\hat y_{i,t+h|t};L_{i,s},U_{i,s}),
\quad \eta_{i,t,h}\sim\operatorname{Laplace}\!\left(0,\frac{\Delta_{i,s}}{\varepsilon_y}\right),
\label{eq:laplace-private-forecast}
\end{equation}
where $\Delta_{i,s}=U_{i,s}-L_{i,s}$. With the bounds fixed, replacing one forecast coordinate has sensitivity $\Delta_{i,s}$, giving event-level $\varepsilon_y$-LDP with noise variance $2(\Delta_{i,s}/\varepsilon_y)^2$. Estimating the bounds from protected data, or protecting all forecasts in a time window or a complete series, requires additional privacy accounting.

For fixed $\mathbf P_h^{(m)}=\mathbf S\mathbf G_h^{(m)}$, client $i$ sends $c^{(m),\mathrm{DP}}_{j\leftarrow i,t,h}=P_h^{(m)}[j,i]\hat y^{\mathrm{DP}}_{i,t+h|t}$ to recipient $j$. Summing the received contributions gives $\widetilde{\mathbf y}^{(m),\mathrm{DP}}_{t+h|t}=\mathbf P_h^{(m)}\hat{\mathbf y}^{\mathrm{DP}}_{t+h|t}$, so the reconciled forecasts remain coherent. Each private forecast is reused for all recipients and methods, making the contributions post-processing of a single release. A recipient who knows a non-zero coefficient can recover the perturbed forecast by division.

\subsection{Experimental settings and results}
The one-step experiments hold the non-private FHF models and reconciliation matrices fixed while varying $\varepsilon_y$. The mean slot-specific sensitivities are $\overline\Delta=2211.782$ for GEF2017 and $1.734$ for AusGrid2013. The budgets in Table~\ref{tab:private-base-forecast-cwdr-results} apply to separate configurations. Releasing their outputs together requires composition of the privacy losses.

\begin{table}[H]
\centering
\begin{threeparttable}
\caption{Accuracy of distributed reconciliation with locally private base forecasts and slot-specific sensitivities.}
\label{tab:private-base-forecast-cwdr-results}
\small
\begin{tabular}{lccccc}
\toprule
& & \multicolumn{2}{c}{$f$MinTs} & \multicolumn{2}{c}{$f$WLSv} \\
\cmidrule(lr){3-4}\cmidrule(lr){5-6}
Dataset & $\varepsilon_y$ & MASE & RMSSE & MASE & RMSSE \\
\midrule
\multirow{4}{*}{GEF2017}
& 1  & 23.114 & 23.535 & 13.763 & 14.356 \\
& 5  & 4.633  & 4.715  & 2.769  & 2.884 \\
& 10 & 2.330  & 2.369  & 1.407  & 1.461 \\
& 20 & 1.189  & 1.208  & 0.740  & 0.768 \\
\midrule
\multirow{4}{*}{AusGrid2013}
& 1  & 15.777 & 11.001 & 9.929 & 7.574 \\
& 5  & 3.463  & 2.427  & 2.421 & 1.829 \\
& 10 & 2.076  & 1.507  & 1.626 & 1.277 \\
& 20 & 1.488  & 1.161  & 1.304 & 1.090 \\
\bottomrule
\end{tabular}
\end{threeparttable}
\end{table}

In Table~\ref{tab:private-base-forecast-cwdr-results}, forecast errors decrease as $\varepsilon_y$ increases, with $f$WLSv giving lower errors than $f$MinTs on both datasets. Even at $\varepsilon_y=20$, however, $f$WLSv MASE on GEF2017 is 0.740, compared with 0.177 without privacy. Thus, the added noise can substantially reduce accuracy even though the reconciled forecasts remain coherent. For example, an 18:00 base forecast of 1.200 with bounds $L=0.723$ and $U=1.785$ gives $\Delta\approx1.062$. At $\varepsilon_y=5$, the Laplace scale is approximately 0.212, and a noise draw of 0.195 gives a private forecast of 1.395. A reconciliation coefficient of 0.200 produces a contribution of approximately 0.279. Division by the coefficient recovers the private forecast. The example values are rounded to three decimals.

\clearpage
\newpage
\printbibliography
\end{document}